\documentclass[journal]{IEEEtran}
\usepackage{amsmath,amsfonts}
\usepackage{algorithmic}
\usepackage{algorithm}
\usepackage{array}[=2024-06-01] 
\usepackage[caption=false,font=normalsize,labelfont=sf,textfont=sf]{subfig}
\usepackage{textcomp}
\usepackage{stfloats}
\usepackage{url}
\usepackage{verbatim}
\usepackage{graphicx}
\usepackage{cite}
\usepackage{xcolor}
\usepackage{threeparttable}
\usepackage{multirow}
\usepackage{makecell}
\usepackage[hidelinks]{hyperref}
\usepackage{booktabs}
\usepackage{colortbl}
\usepackage{arydshln}
\usepackage[table]{xcolor}
\usepackage[capitalize]{cleveref}
\begin{document}
\raggedbottom

\title{Pro3D-Editor++: Proactive View Grounding for \\ 3D Editing by Reframing Video Priors}

\author{
Mengqi Huang,
Zhendong Mao,~\IEEEmembership{Member,~IEEE},
Yang Zheng,
Nan Chen, \\
Tianhao Qi,
Yuxin Wang,
and Yongdong Zhang,~\IEEEmembership{Fellow,~IEEE}

\thanks{Mengqi Huang, Zhendong Mao, Yang Zheng, and Yongdong Zhang are with the University of Science and Technology of China. E-mail: huangmq@ustc.edu.cn, zdmao@ustc.edu.cn, zy849900389@mail.ustc.edu.cn, and zhyd73@ustc.edu.cn. Nan Chen is with the Hong Kong University of Science and Technology. E-mail: nchenat@connect.ust.hk. Tianhao Qi is with the University of California, Santa Cruz. E-mail: tqi20@ucsc.edu. Yuxin Wang is with Frame-X. E-mail: wangyuxin@frame-x.ai.}
\thanks{Corresponding author: Zhendong Mao.}
}

\markboth{Pro3D-Editor++: Proactive View Grounding for 3D Editing}%
{Huang \MakeLowercase{\textit{et al.}}: Pro3D-Editor++}

\maketitle

\begin{abstract}
Text-guided 3D editing aims to modify a 3D object according to a user instruction while preserving editing-unrelated content and maintaining cross-view consistency. However, existing methods often apply editing guidance to \emph{pre-defined} views without explicitly accounting for their relevance to the editing intent. This mismatch can lead to over-propagation of editing semantics to irrelevant views or under-propagation when the pre-defined views inadequately expose the target regions. To address this challenge, we introduce Pro3D-Editor++, a \emph{proactive} view-grounding framework that explicitly establishes the correspondence between editing intent and viewpoints, enabling intent-dependent view conditioning and consistent cross-view semantic propagation.
Conceptually, our key idea is to reframe 3D editing as orbital video editing, where the temporal dimension naturally corresponds to the viewpoint dimension, enabling us to harness pretrained video priors to proactively model editing-view correspondences.
Technically, Pro3D-Editor++ introduces a \emph{Proactive View Grounding} architecture, comprising a \emph{View Grounding Router} and \emph{View Grounding Attention}, to establish editing-view correspondences and adaptive semantic conditioning in the video latent space. To learn this grounding capability, we develop a \emph{Curriculum Grounding Learning} strategy, which combines paired orbital-video supervision with a training curriculum that transitions from pre-defined view priors to learned editing-view correspondences. Finally, \emph{Rubric-Guided Policy Alignment} aligns the video editing policy with 3D editing objectives through fine-grained rewards.
Extensive experiments demonstrate our superiority across diverse editing scenarios, \emph{e.g.}, addition, deletion, part replacement, and style replacement.
We simultaneously improve editing controllability, unedited preservation, and editing quality, with relative improvements of 3.7\%, 25.1\%, and 15.9\% in CLIP-T, LPIPS, and FID, respectively, outperforming state-of-the-art methods across all metrics.
Our code is released at \url{https://shuoyueli4519.github.io/Pro3D-Editor-PlusPlus-Web}.
\end{abstract}


\flushbottom

\section{Introduction}

\IEEEPARstart{T}{ext}-guided 3D editing \cite{li2024instant3d, li2026voxhammer, nie2026editflow3d, xu2026beyond, wei2026unifying} aims to modify a given 3D object according to a user-provided instruction while preserving content unrelated to the intended edit and maintaining cross-view consistency. This capability enables flexible and personalized 3D asset creation for applications in games, film production, and other creative domains. Although 2D and 3D editing share the goal of instruction-driven manipulation, they differ fundamentally in \emph{how editing intent is grounded in visual content}. In 2D editing, the input image specifies the viewpoint from which the content is observed and edited, providing an explicit \textbf{\emph{view-grounded}} context. In contrast, a 3D object admits multiple viewpoints whose relevance varies with the editing intent, yet the input object alone does not specify which views are relevant to the intended edit. This leaves the editing intent \textbf{\emph{ungrounded in the viewpoint space}}. A central challenge in 3D editing \cite{shi2023dynamic} is therefore to \textbf{\emph{establish the correspondence between editing intent and 3D viewpoints}}.

\begin{figure*}
  \centering
  \includegraphics[width=1.0
  \linewidth]{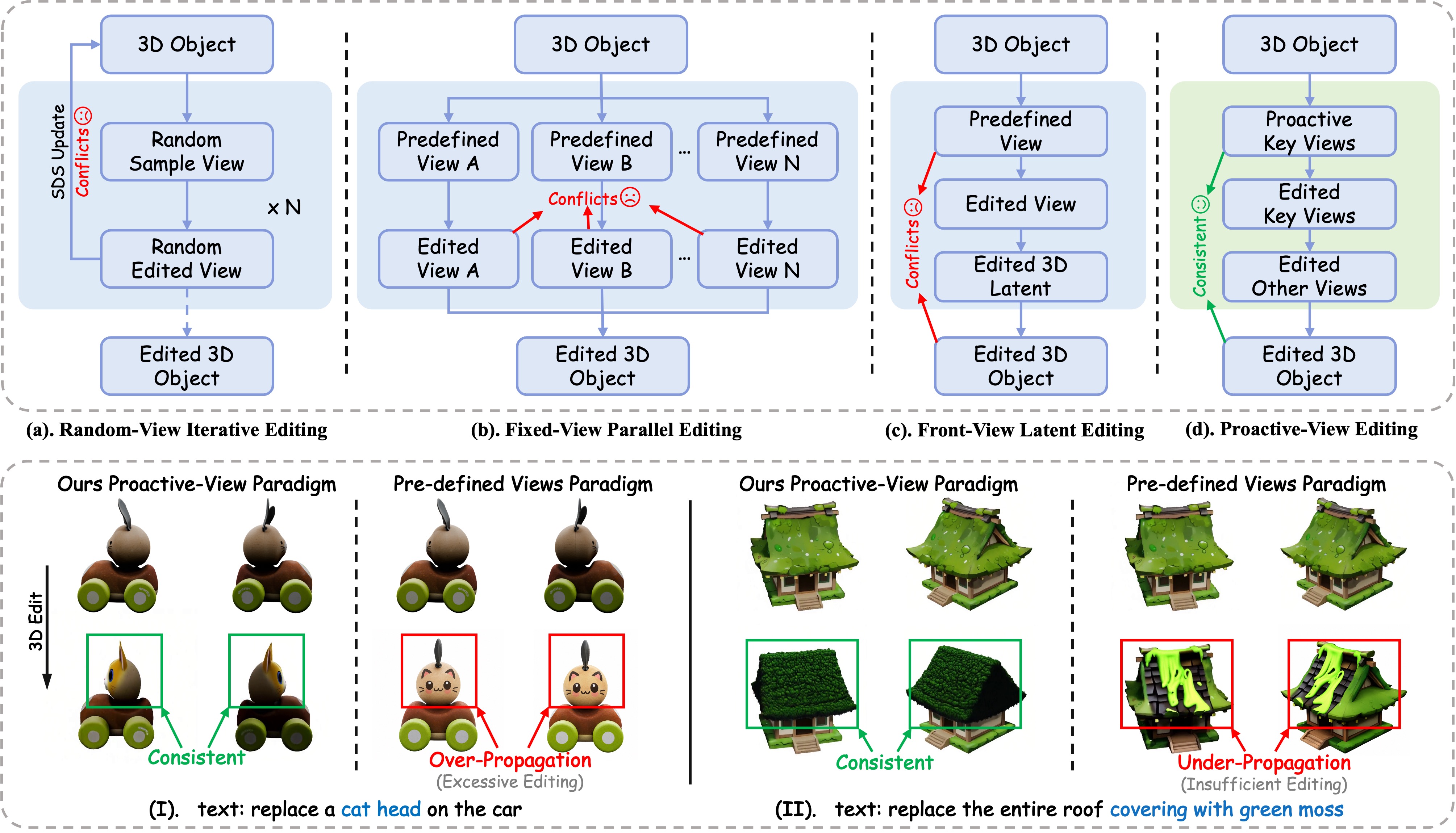}
  \caption{\textbf{Comparison of 3D editing paradigms.} Existing approaches rely on a Pre-defined Views Paradigm, encompassing three streams: (a)~\emph{Random-View Iterative Editing}, (b)~\emph{Fixed-View Parallel Editing}, and (c)~\emph{Front-View Latent Editing}. By uniformly propagating semantics across pre-defined views regardless of the editing intent, these methods suffer from over- or under-propagation of edits. In contrast, (d)~our Proactive-View Editing Paradigm dynamically identifies instruction-relevant key views and adaptively grounds editing semantics. It achieves view-consistent editing, whereas existing methods exhibit over-propagation in (I) (\emph{e.g.}, duplicated cat faces) and under-propagation in (II) (\emph{e.g.}, insufficient moss coverage on the roof).}
  \label{introduction}
\end{figure*}

Existing text-guided 3D editing methods typically rely on \textbf{pre-defined views} to perform and propagate edits across viewpoints, and can be broadly categorized into three streams.
The first, \emph{Random-View Iterative Editing}, repeatedly samples individual viewpoints and uses diffusion-based guidance to iteratively optimize the 3D representation, as illustrated in \cref{introduction}(a). In Vox-E \cite{sella2023vox}, the diffusion model provides optimization gradients through score distillation sampling (SDS) \cite{poole2022dreamfusion}.
The second, \emph{Fixed-View Parallel Editing}, jointly edits a fixed set of rendered views before updating the 3D object, as illustrated in \cref{introduction}(b). For example, PrEditor3D \cite{erkocc2025preditor3d} applies prompt-to-prompt image editing to rendered images from fixed viewpoints and reconstructs the edited 3D object from the resulting views. Although joint editing facilitates coordination across views, the fixed view set does not adapt to the visibility requirements of different editing intents.
The third, \emph{Front-View Latent Editing}, edits a frontal view and uses the result to condition updates to the native 3D representation, as illustrated in \cref{introduction}(c). For example, Nano3D \cite{ye2026nano3d} employs a multimodal large language model (MLLM) to edit the frontal image and uses the edited result to guide the modification of 3D latent features. Its reliance on frontal guidance limits its ability to address edits whose target regions are poorly exposed from this viewpoint.
Despite their different formulations, these paradigms primarily emphasize the propagation of editing semantics across views or into the 3D representation, while \textbf{ignoring the correspondence between editing intent and~viewpoints}.

This overlooked correspondence poses a central challenge to precise and consistent 3D editing: viewpoints differ in their relevance to a given editing intent. Some views clearly expose the target regions, whereas others provide limited or no visual evidence relevant to the intended modification. Applying editing guidance to pre-defined views without accounting for these differences can lead to two failure modes: \textbf{over-propagation} and \textbf{under-propagation} of editing semantics. Over-propagation occurs when editing semantics extend to irrelevant viewpoints, potentially introducing cross-view inconsistencies such as Janus artifacts (\emph{e.g.}, duplicate faces on a single object), as shown in \cref{introduction}(I). Conversely, under-propagation occurs when the pre-defined views inadequately expose the target regions, leaving the intended modification incomplete across the 3D object (\emph{e.g.}, green moss covering only part of the intended roof surface), as illustrated in \cref{introduction}(II). Together, these failure modes highlight a \textbf{mismatch between pre-defined views and intent-dependent viewpoint relevance}, motivating explicit modeling of editing-view correspondences to guide where editing semantics should be applied and how they should propagate.

To address this mismatch, we introduce Pro3D-Editor++, a \textbf{\emph{proactive view-grounding}} framework that explicitly establishes the correspondence between editing intent and viewpoints to guide cross-view semantic propagation. As illustrated in \cref{introduction}(d), our framework identifies instruction-relevant views and adaptively conditions them on the editing intent, mitigating over-propagation to irrelevant views and under-propagation caused by insufficient exposure of the target regions.
Our key idea is to reframe 3D editing as \textbf{\emph{orbital video editing}}, where the temporal dimension naturally corresponds to the viewpoint dimension. This formulation provides a unified space for modeling editing-view correspondences: pretrained video priors capture dependencies across viewpoints, while proactive view grounding harnesses these priors to relate the editing intent to the visual content of individual views and adapt semantic conditioning accordingly. In this way, Pro3D-Editor++ shifts from \emph{\textbf{passively} propagating edits over pre-defined views} to \emph{\textbf{proactively} grounding editing intent in the viewpoint space}, enabling precise editing and consistent cross-view semantic propagation.

Technically, Pro3D-Editor++ integrates \emph{proactive view grounding} with pretrained video priors within a \emph{render-edit-reconstruct} pipeline. Given a 3D object and an editing instruction, it first renders an orbital video by sampling viewpoints along a camera trajectory, representing the sampled views as an ordered sequence of video frames. Editing is then performed in the video latent space, where proactive view grounding adapts semantic conditioning according to each view's relevance to the editing intent, while pretrained video priors support consistent propagation across views. Finally, the edited orbital frames serve as multi-view observations for reconstructing the target 3D object.

\begin{figure*}
\centering
\includegraphics[width=1.0\linewidth]{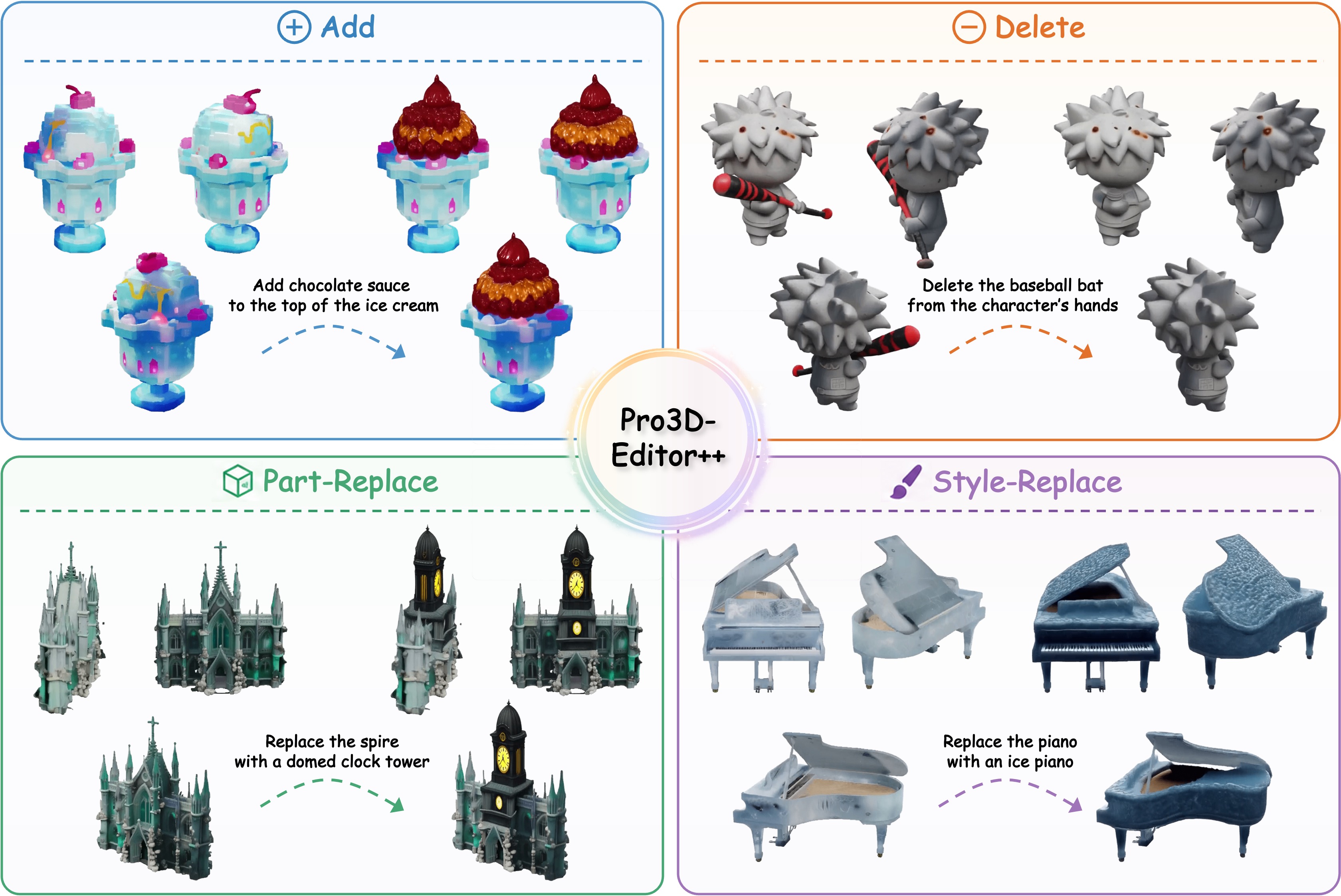}
\caption{\textbf{High-quality 3D object editing results produced by Pro3D-Editor++.} Given an input 3D mesh and a user-provided editing prompt, our framework uses an orbital video as an intermediate representation and a video editing model to generate an edited 3D mesh. It supports a diverse set of editing operations, including addition, deletion, and part replacement for local modifications, as well as style replacement for global style transformations.}
\label{imageshow}
\end{figure*}

To realize this framework, we develop three key components.
First, \textbf{Proactive View Grounding} establishes editing-view correspondences through a \emph{View Grounding Router} and \emph{View Grounding Attention}. The former derives instruction-driven routing from cross-attention between instruction tokens and latent visual features, while the latter translates these routing decisions into differentiated semantic conditioning across views.
Second, \textbf{Curriculum Grounding Learning} enables the acquisition of this grounding capability through paired data construction and staged optimization. Using our conference method \cite{zheng2026pro3d}, we construct paired source and edited 3D objects and render them into view-aligned orbital videos, providing supervision for intended modifications and content preservation. The curriculum initially decouples router learning from backbone adaptation under pre-defined view priors, then relaxes prior supervision and transitions to joint optimization. This progression mitigates early grounding collapse and enables editing-view correspondences to be learned from the editing objective.
Third, \textbf{Rubric-Guided Policy Alignment} bridges video-space optimization and holistic 3D editing objectives. We establish a multi-dimensional rubric covering editing correctness, unedited preservation, structural integrity, object-count consistency, and cross-view consistency. A rubric-guided video evaluator jointly assesses source and edited orbital videos against the instruction, producing rewards that guide policy refinement through group-relative optimization.
Together, these components integrate editing-view modeling, curriculum-based learning, and 3D-oriented policy alignment within a unified~framework.

Our main contributions are summarized as follows:
\begin{itemize}
\item \textbf{Concept.} We introduce \emph{proactive view grounding} for text-guided 3D editing, explicitly establishing editing-view correspondences to address over-propagation and under-propagation of editing semantics. By reframing 3D editing as orbital video editing, we harness pretrained video priors for intent-dependent view conditioning and consistent cross-view propagation.

\item \textbf{Methodology.} We develop Pro3D-Editor++, which combines a \emph{View Grounding Router} and \emph{View Grounding Attention} for instruction-driven routing and adaptive semantic conditioning. \emph{Curriculum Grounding Learning} stabilizes the acquisition of editing-view correspondences, while \emph{Rubric-Guided Policy Alignment} aligns the video editing policy with holistic 3D editing objectives.

\item \textbf{Evaluation.} We introduce a \emph{Rubric-Guided 3D Evaluator} assessing five dimensions: editing correctness, unedited preservation, structural integrity, object-count consistency, and cross-view consistency.

\item \textbf{Performance.} We achieve simultaneous improvements in editing controllability, unedited preservation, and editing quality, with relative gains of 3.7\%, 25.1\%, and 15.9\% in CLIP-T, LPIPS, and FID, respectively, over the best-performing baseline for each metric.
\end{itemize}

\section{Related Work}

\subsection{Comparison with the Conference Version}

This manuscript extends our conference paper, Pro3D-Editor~\cite{zheng2026pro3d}, presented at the Conference on Neural Information Processing Systems (NeurIPS) 2025. The conference version introduced a \emph{Progressive-Views Editing} paradigm that adaptively selects a \emph{single} editing-salient primary view, propagates its editing semantics to a set of key views, and subsequently updates the full 3D object. This design demonstrated the value of instruction-aware view selection for precise and consistent 3D editing, motivating the broader formulation of \emph{proactive view grounding} in this work.

Although the primary view is selected adaptively, the conference version constructs its six key views using \emph{\textbf{pre-defined camera poses relative to that view}}. Their relative arrangement therefore remains fixed across editing instructions, limiting adaptation to the visibility requirements of different edits. In contrast, Pro3D-Editor++ jointly models the editing instruction and latent visual features of a dense orbital video to identify instruction-relevant key frames during denoising. This redesign \emph{\textbf{extends adaptive selection from a single primary view to the entire set of editing key views}} and uses the resulting correspondences to control semantic conditioning. The journal version thus advances from primary-view-guided propagation to learned editing-view grounding within a unified video editing framework. The major extensions include:

\textbf{(1) Redesigned Editing Paradigm for Intent-Dependent View Grounding.}
The conference version selects a single editing-salient primary view and propagates its editing semantics through key views with a fixed relative arrangement. In contrast, Pro3D-Editor++ introduces \emph{proactive view grounding}, extending adaptive selection to the entire set of editing key views by reformulating 3D editing as orbital video editing to harness pretrained video priors.

\textbf{(2) Novel Grounding Architecture and Dedicated Learning Strategy.}
To realize this paradigm, we introduce a new \emph{Proactive View Grounding} architecture, comprising a \emph{View Grounding Router} for instruction-driven latent-frame selection and \emph{View Grounding Attention} for differentiated semantic conditioning across views. We further develop \emph{Curriculum Grounding Learning}, which combines paired orbital-video supervision with staged optimization. This strategy mitigates early routing collapse by transitioning from pre-defined view priors to learned editing-view correspondences, enabling stable acquisition of proactive grounding capability.

\textbf{(3) Novel Rubric-Guided Evaluation and Policy Alignment.}
We introduce a \emph{Rubric-Guided 3D Evaluator} that jointly assesses editing correctness, unedited preservation, structural integrity, object-count consistency, and cross-view consistency. Beyond evaluation, we adapt these criteria into a \emph{Rubric-Guided Video Evaluator} to provide rewards for \emph{Rubric-Guided Policy Alignment}. This extension bridges video-space optimization and holistic 3D editing objectives, complementing paired supervision with feedback on 3D editing~quality.

\textbf{(4) Significant Performance and Efficiency Gains.}
Compared with the conference version, Pro3D-Editor++ simultaneously improves editing controllability, unedited preservation, and editing quality, increasing CLIP-T by 3.8\% and reducing LPIPS and FID by 41.6\% and 34.4\%, respectively. Furthermore, editing time decreases from approximately 90 to 15 minutes per object, achieving a $6\times$ speedup.

\subsection{3D Object Editing}
Compared with 2D image editing \cite{brooks2023instructpix2pix}, 3D object editing introduces the additional challenge of maintaining spatial consistency across diverse viewpoints \cite{wang2023giganticnvs}. Existing text-guided 3D editing methods typically rely on pre-defined views to perform and propagate edits, and can be broadly categorized into three streams.

\textbf{Random-View Iterative Editing.} Early methods \cite{huang2025dreamwaltz, zhuang2023dreameditor} repeatedly sample individual views of a 3D object, perform 2D editing or obtain view-specific guidance, and use the resulting information to iteratively optimize the underlying 3D representation. By progressively incorporating edits from individual views, these methods gradually align the 3D object with the editing instruction. However, independently processing different views can introduce inconsistent editing semantics across viewpoints, potentially causing unintended modifications and over-propagation artifacts such as the Janus problem.

\textbf{Fixed-View Parallel Editing.} To improve cross-view consistency, subsequent methods \cite{kamata2023instruct} jointly edit a pre-defined set of rendered views and use the edited results to update the underlying 3D representation. For example, PrEditor3D \cite{erkocc2025preditor3d} employs prompt-to-prompt image editing to simultaneously modify rendered images from fixed viewpoints. While jointly editing multiple views provides stronger cross-view constraints, these methods generally apply the same editing semantics across the selected views, without explicitly considering whether each viewpoint is relevant to the editing instruction. This can lead to unnecessary semantic propagation to viewpoints where the intended modification is weakly exposed or irrelevant, while the number of jointly processed views also limits the achievable viewpoint coverage.

\textbf{Front-View Latent Editing.} More recent methods \cite{xie2025navinerf++, hong2024lrm, xu2024instantmesh, tang2025volgen} directly manipulate native 3D representations using view-dependent guidance, such as edited reference views or other conditioning signals. For example, Nano3D \cite{ye2026nano3d} first edits a frontal view with an MLLM and then uses the edited result as a control condition to guide the modification of 3D latent features. By directly injecting the editing information into the native 3D representation, these methods avoid repeatedly optimizing multiple rendered views. However, their editing process relies on a fixed or externally selected viewpoint, whose relevance to the editing instruction is not explicitly determined. When the selected viewpoint does not adequately expose the region relevant to the intended edit, the provided guidance may be insufficient, leading to under-propagation of the desired modification.

Despite their different formulations, these three streams share a common limitation: they primarily rely on pre-defined viewpoints and focus on propagating editing semantics across views or into the 3D representation, while overlooking the correspondence between editing intents and 3D viewpoints. In contrast, we formulate 3D object editing as orbital video editing, where the temporal dimension naturally corresponds to the viewpoint dimension of the 3D object. Our approach models dense views along a full $360^\circ$ trajectory \cite{wang2024perf} and explicitly grounds editing semantics to instruction-relevant viewpoints, allowing the video prior to exploit dense cross-view dependencies while selectively applying editing semantics only where they are relevant to the intended edit.

\subsection{Video Editing Models}
Recent video editing methods \cite{liu2024video, tokenflow2023, ku2024anyv2v} build upon pretrained image or video diffusion models, using model adaptation or inference-time control to achieve consistent edits. Earlier video generation models, such as AnimateDiff \cite{guo2023animatediff}, VideoCrafter \cite{chen2023videocrafter1, chen2024videocrafter2}, and DynamiCrafter \cite{xing2024dynamicrafter}, adopt U-Net architectures \cite{ronneberger2015u} with decoupled spatial and temporal attention modules to preserve motion consistency in dynamic videos. More recently, diffusion transformer (DiT)-based video foundation models \cite{zhang2025region, zhang2025v2edit}, represented by Wan2.1-VACE \cite{jiang2025vace}, replace convolutional U-Nets with stacked transformer blocks \cite{peebles2023scalable, lipman2022flow}, enabling stronger long-range dependency modeling and improved global consistency across video frames. In our task, we focus on editing rendered videos of 3D objects. Unlike natural videos, rendered 3D object videos can be viewed as multi-view observations of the same static object, where viewpoint changes dominate the visual variation. Consequently, preserving cross-view spatial consistency, rather than motion coherence, becomes the primary challenge. Therefore, we build upon the DiT-based Wan2.1-VACE, whose long-range modeling capability is better suited for preserving cross-view spatial consistency in rendered 3D object videos.

\subsection{3D Reconstruction from Multiple Views}
Recent multi-view reconstruction methods have explored diverse 3D representations, including Neural Radiance Fields (NeRF) \cite{mildenhall2021nerf}, 3D Gaussian Splatting (3DGS) \cite{kerbl20233d, xu2024grm, wu2025deferredgs}, point clouds \cite{qi2017pointnet}, and meshes. NeRF-based approaches \cite{muller2022instant, yu2021pixelnerf, wang2023sparsenerf} optimize neural radiance fields parameterized by multilayer perceptrons (MLPs) using multi-view images as supervision to recover the underlying 3D geometry and appearance. 3DGS-based methods \cite{fan2024instantsplat, smart2024splatt3r, charatan2024pixelsplat, chen2024mvsplat} represent scenes as sets of 3D Gaussians reconstructed from multi-view observations through iterative optimization or feed-forward prediction. Beyond optimization-based approaches, feed-forward reconstruction methods \cite{wang2024dust3r, leroy2024grounding, wu2026point3r}, such as VGGT \cite{wang2025vggt}, directly infer point-cloud-based 3D structures from sparse multi-view inputs through large-scale vision models. More recently, generation-based approaches \cite{xiang2025structured, xiang2026native, zhao2025hunyuan3d, yang2025wonder3d++}, such as ReconViaGen \cite{chang2026reconviagen} and ROAR-3D \cite{sun2026roar}, leverage priors from 3D generative models to recover complete 3D meshes from multi-view~observations.

\begin{figure*}
  \centering
  \includegraphics[width=1.0\linewidth]{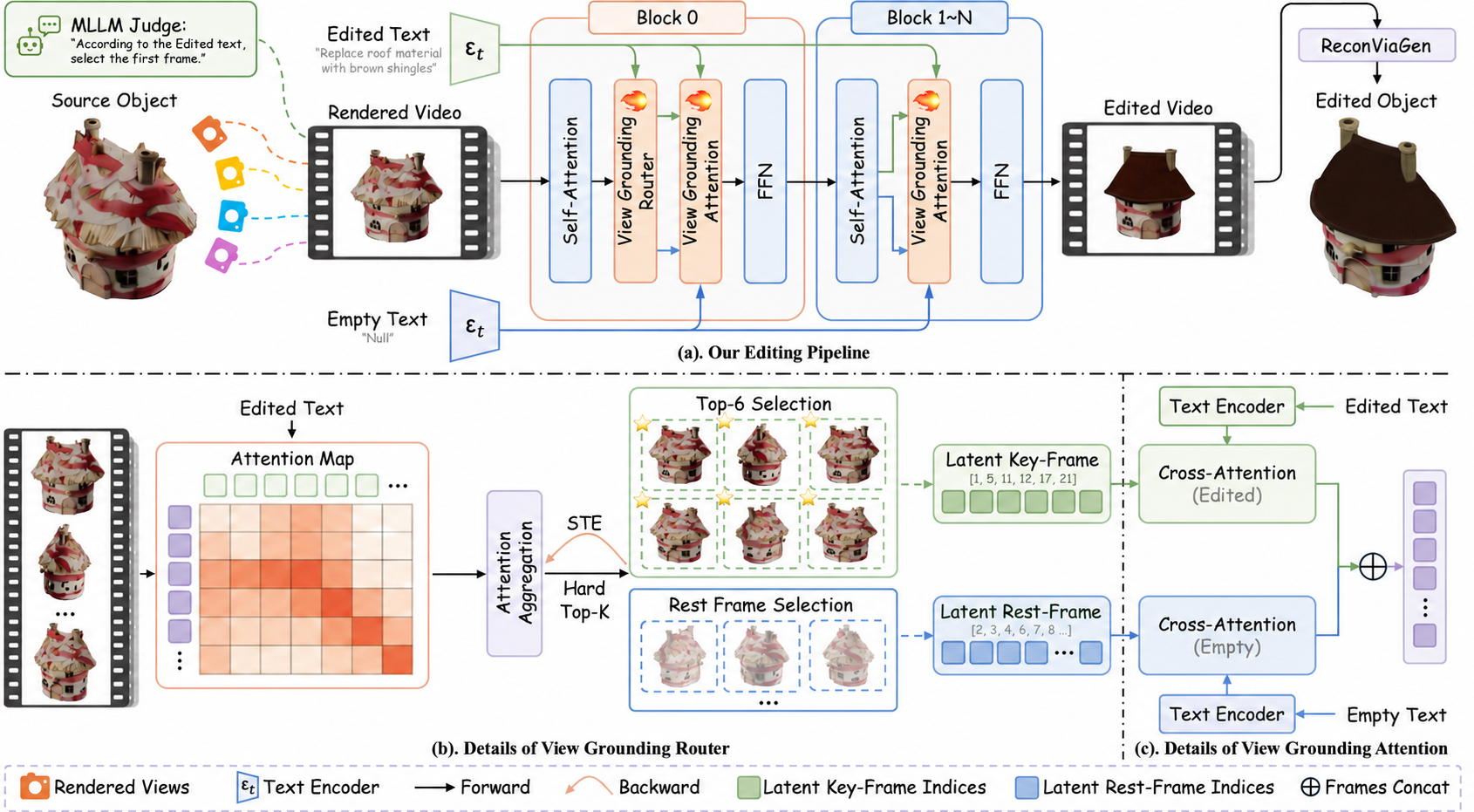}
  \caption{\textbf{Method overview.} (a) Pro3D-Editor++ renders the source object into an orbital video, edits it through proactive view grounding, and reconstructs the edited object. (b) The View Grounding Router computes instruction--visual alignment over the latent sequence and selects instruction-relevant latent frames at each denoising step. Its projections inherit pretrained text--visual alignment parameters. (c) View Grounding Attention applies instruction conditioning to the selected frames and empty-text conditioning to the remaining frames. Straight-through weights connect the selected attention outputs to the router during training, while the video backbone retains cross-view interactions.}
  \label{framework}
\end{figure*}

\section{Methodology: Pro3D-Editor++}

Given a 3D object $\mathcal O$ and an editing instruction $c$, our goal is to produce an edited object $\mathcal O_{\mathrm{edit}}$ that fulfills the instruction while preserving unrelated content and maintaining cross-view consistency. Pro3D-Editor++ addresses this task through proactive view grounding: it learns where to apply direct editing guidance within an orbital video and uses pretrained video priors to propagate the resulting modifications across~views.

We first present the overall framework in \cref{overall_framework}. We then describe the Proactive View Grounding architecture in \cref{model_architecture} and its Curriculum Grounding Learning strategy in \cref{training_strategy}. Finally, \cref{reward} introduces Rubric-Guided Policy Alignment, which refines the video editing policy according to 3D editing criteria.

\subsection{Overall Framework}
\label{overall_framework}
As illustrated in \cref{framework}(a), the framework comprises rendering, video editing, and 3D reconstruction:
\begin{equation}
\begin{aligned}
V_{\mathrm{src}} &= \mathcal R(\mathcal O,\mathcal C),\\
V_{\mathrm{edit}} &= \mathcal E_{\theta,\phi}(V_{\mathrm{src}},c),\\
\mathcal O_{\mathrm{edit}} &= \mathcal G(V_{\mathrm{edit}}),
\end{aligned}
\label{eq:review_pipeline}
\end{equation}
where $V_{\mathrm{src}}$ and $V_{\mathrm{edit}}$ are the source and edited orbital videos, $\mathcal C$ is an orbital camera trajectory, $\mathcal R$ is the renderer, $\mathcal E_{\theta,\phi}$ is the video editor, and $\mathcal G$ is an off-the-shelf reconstruction model. Here, $\theta$ denotes the trainable editing adapter parameters and $\phi$ denotes the grounding router parameters; pretrained model parameters are kept fixed.

We first render candidate views and use an MLLM to identify an editing-informative primary view, whose camera pose defines the starting viewpoint of an orbital trajectory. Dense sampling along this trajectory produces an ordered sequence of multi-view observations. Given the encoded sequence, the View Grounding Router learns to select instruction-relevant latent frames for direct semantic conditioning during denoising. Thus, trajectory initialization establishes the candidate view sequence, whereas proactive view grounding determines how editing guidance is allocated across that sequence according to the editing intent.

Our formulation builds on a pretrained video-to-video editing model. The encoder of its video variational autoencoder (VAE) maps the source rendered sequence into $F$ latent frames, which we denote by $\mathcal H_{\mathrm{src}}$ and use as the source conditioning context. With temporal compression, each latent frame represents a neighborhood of viewpoints along the orbit. The correspondence between video time and camera viewpoint allows temporal interactions to capture relationships among observations of the same object. Within this representation, our architecture learns an instruction-dependent conditioning pattern while retaining the model's pretrained capacity to coordinate changes across~frames.

The central design is to make this conditioning pattern learnable from the editing task. Proactive View Grounding determines where direct guidance enters the latent sequence; Curriculum Grounding Learning acquires this capability without annotated relevant-view labels; and Rubric-Guided Policy Alignment refines the resulting policy using criteria that reflect the edited object's quality. Together, these components integrate view selection, video editing, and 3D-oriented feedback, with the learned grounding architecture retained throughout subsequent policy alignment and inference.

\subsection{Proactive View Grounding}
\label{model_architecture}
Conditioning every latent frame directly on the same instruction does not explicitly distinguish viewpoints by their relevance to the intended edit. We therefore introduce \emph{Proactive View Grounding}, comprising a \emph{View Grounding Router} that allocates instruction guidance across latent frames and \emph{View Grounding Attention} that implements the resulting conditioning pattern. The router is evaluated at each denoising step, and its decisions are shared across the backbone's text--visual attention layers within that step. Relevance is thus reassessed as the latent content evolves, rather than being fixed once for the entire editing trajectory.

\subsubsection{View Grounding Router}
Given noisy video latents $z_t$ at denoising step $t$ and an instruction $c$, the router computes text--visual alignment over the full latent sequence. We omit the denoising-step subscript $t$ from the features, scores, and weights for clarity. Frozen embedding layers produce visual tokens $X\in\mathbb R^{F\times P\times D}$ and projected instruction tokens $E_c\in\mathbb R^{L\times D}$. Here, $F$ is the number of latent frames, $P$ is the number of spatial tokens per frame, $L$ is the instruction token count, and $D$ is the shared hidden dimension. Trainable projections with normalization map $X$ and $E_c$ to queries and keys $q_{h,f,u}$ and $k_{h,\ell}$ for attention head $h$, frame $f$, spatial position $u$, and text token $\ell$. Initializing these transformations from pretrained cross-attention transfers an existing text--visual alignment prior to the router. The router processes the embedded noisy latents directly, producing a shared view-level decision before instruction conditioning is applied throughout the backbone.

With $H$ attention heads, each query and key has dimension $d_h=D/H$. We define the scaled alignment score as $\alpha_{h,f,u,\ell}=q_{h,f,u}^{\top}k_{h,\ell}/\sqrt{d_h}$. For each text token, we normalize these scores across \emph{all video spatiotemporal tokens}:
\begin{equation}
 a_{h,f,u,\ell} =
 \frac{\exp(\alpha_{h,f,u,\ell})}
 {\sum_{f'=1}^{F}\sum_{u'=1}^{P}\exp(\alpha_{h,f',u',\ell})}.
\label{eq:router_attn}
\end{equation}
Here, $a_{h,f,u,\ell}$ is the normalized attention weight linking visual position $(f,u)$ to instruction token $\ell$ in head $h$. Normalization over all frames makes views compete for instruction evidence. This preserves relative instruction evidence across the orbit, allowing pooling to distinguish views that expose the intended target. Summing over spatial positions and averaging over instruction tokens yields the score $s_{f,h}$ for frame $f$ in head $h$:
\begin{equation}
 s_{f,h}=\frac{1}{L}\sum_{\ell=1}^{L}\sum_{u=1}^{P}a_{h,f,u,\ell}.
\label{eq:review_pool}
\end{equation}
In particular, $\sum_f s_{f,h}=1$, while individual frame scores retain their text--visual dependence. A two-layer MLP maps the vector $s_{f,:}$ of all head scores to a routing logit $r_f$, which is normalized into the frame selection probability $p_f$:
\begin{equation}
 r_f=\operatorname{MLP}(s_{f,:}),\qquad
 p_f=\frac{\exp(r_f)}{\sum_{j=1}^{F}\exp(r_j)}.
\label{eq:review_router_prob}
\end{equation}
The $K$ frames with the highest probabilities form the selected index set $\mathcal I_t$, where $K$ is the number of frames receiving direct instruction conditioning. This fixed budget controls the extent of direct guidance, while the selected views adapt to the instruction and current latent content.

To connect hard routing to the editing objective, we define a binary mask $m_f$, equal to $1$ for $f\in\mathcal I_t$ and $0$ otherwise. We obtain the selected-set probabilities $\widetilde p_f$ and straight-through routing weights $w_f$ \cite{bengio2013estimating}:
\begin{equation}
 \widetilde p_f=\frac{m_fp_f}{\sum_{j=1}^{F}m_jp_j},\qquad
 w_f=m_f+\widetilde p_f-\operatorname{sg}(\widetilde p_f).
\label{eq:review_ste}
\end{equation}
Here, $\operatorname{sg}$ is the stop-gradient operator. Thus, $w_f=m_f$ in the forward pass, while its backward pass differentiates through $\widetilde p_f$. The discrete Top-$K$ indices themselves are not differentiated. The weights enter the attention computation below, providing the gradient path from the editing objective to the router.

\begin{figure*}
  \centering
  \includegraphics[width=1.0\linewidth]{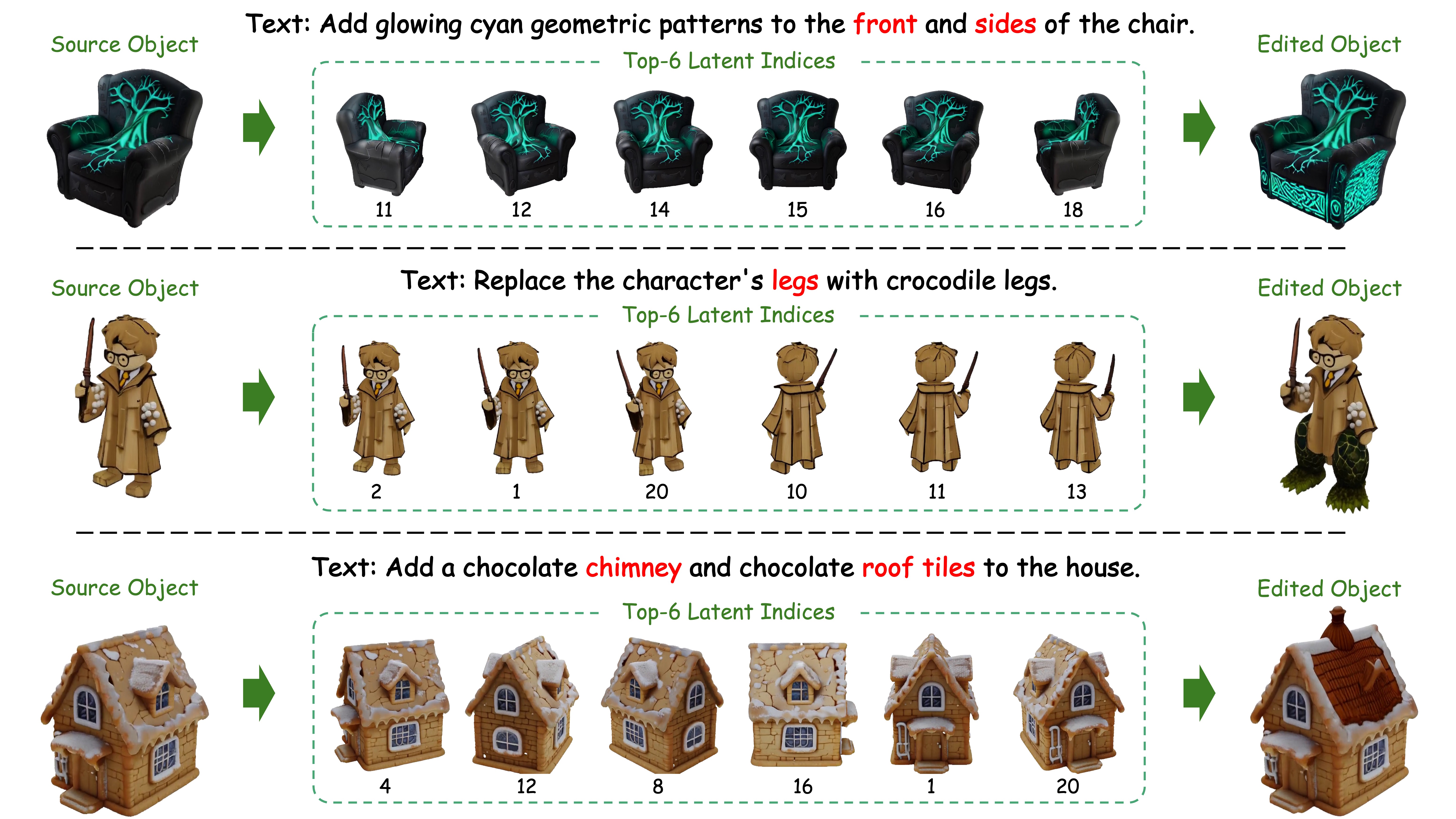}
  \caption{\textbf{Visualization of the Top-6 latent key-frame indices selected by the View Grounding Router.} The numbers beneath the images denote the selected latent indices, and each image shows the first frame of the decoded video segment corresponding to that latent index. The router adaptively selects editing-relevant viewpoints according to the editing instruction, \emph{e.g.}, focusing on the front and side views for chair editing, the front and back views for leg editing, and the corresponding views for localized edits on the chimney and roof tiles. }
  \label{router_show}
\end{figure*}

\subsubsection{View Grounding Attention}
As shown in \cref{framework}(c), View Grounding Attention applies instruction conditioning to the selected frames and empty-text conditioning to the remaining frames. For a given backbone block, let $x_f$ be the visual features of frame $f$ and $\operatorname{CA}_{\theta}$ its cross-attention operator, with trainable adapter parameters drawn from $\theta$. The text conditions are the projected instruction tokens $E_c$ and projected empty-text tokens $E_{\emptyset}$. Both conditions use the same frozen text embedding layers, preserving a shared representation space for the two branches. Block indices and normalization are omitted for clarity. Using the selected frame set $\mathcal I_t$ and routing weights $w_f$ from \cref{eq:review_ste}, the feature update $\Delta x_f$ is
\begin{equation}
 \Delta x_f=
 \begin{cases}
 w_f\operatorname{CA}_{\theta}(x_f,E_c),
     & f\in\mathcal I_t,\\
 \operatorname{CA}_{\theta}(x_f,E_{\emptyset}),
     & f\notin\mathcal I_t.
 \end{cases}
\label{eq:review_grounded_ca}
\end{equation}
The two branches share parameters, preserving the pretrained conditioning interface. After branch-specific attention, the features are restored to their original temporal order and added through the residual connection, so subsequent cross-frame interactions retain the orbital structure.

This design separates direct instruction conditioning from cross-view propagation through the backbone's spatiotemporal self-attention. Unselected frames can still change through cross-view interactions: a view may need to reflect an edit without exposing the target sufficiently to guide it. Local edits therefore benefit from views exposing the target part, while extensive changes require guidance across multiple regions. As shown in \cref{router_show}, routing adapts frame selection to the instruction, and grounded attention converts these decisions into the conditioning pattern used during denoising.

\subsection{Curriculum Grounding Learning}
\label{training_strategy}
Learning the router and editing adapters jointly from initialization can cause early grounding collapse, in which the router repeatedly selects a similar frame set across different inputs. We address this issue through \emph{Curriculum Grounding Learning} (CGL), combining paired orbital-video supervision with a transition from teacher-forced view selection to task-driven~routing.

\subsubsection{Paired Orbital-Video Supervision}
\label{data_construction_pipeline}
\begin{figure}
  \centering
  \includegraphics[width=1.0
  \linewidth]{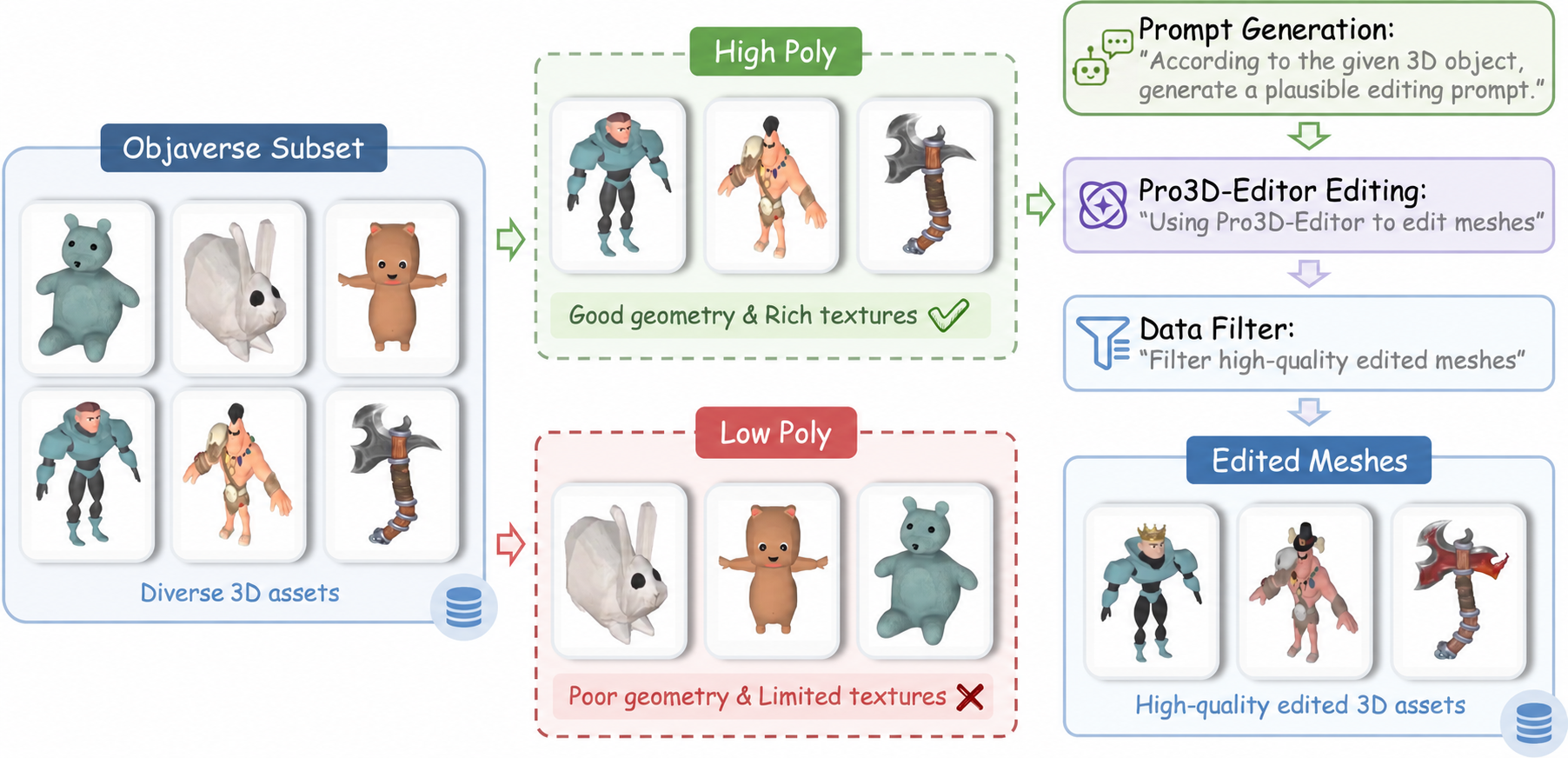}
  \caption{\textbf{Illustration of our cold-start data construction pipeline.} We first select high-quality 3D assets from a subset of Objaverse based on their geometric complexity and texture quality. An MLLM generates plausible editing prompts, and Pro3D-Editor~\cite{zheng2026pro3d} generates the corresponding edited 3D objects. Filtering low-quality outputs yields paired 3D~edits for training.}
  \label{data_construction}
\end{figure}

As illustrated in \cref{data_construction}, we construct a dataset of 2,720 source--edited 3D object pairs using our conference method, Pro3D-Editor \cite{zheng2026pro3d}. The construction comprises four stages.
\begin{enumerate}
\item \textbf{Asset filtering.} Starting from a subset of Objaverse \cite{deitke2023objaverse}, we filter assets by mesh complexity and use Qwen2.5-VL \cite{bai2025qwen25vlreview} to assess texture quality from four canonical views. This yields 13,327 candidate~objects.
\item \textbf{Instruction generation.} For each candidate, Qwen2.5-VL generates five editing instructions covering addition, deletion, and replacement, including both part replacement and global style replacement. With probability $0.1$, we combine two operations into a compound instruction.
\item \textbf{Edit synthesis and filtering.} Pro3D-Editor generates edited assets, which undergo multimodal quality filtering to remove semantic mismatches, geometric artifacts, and severe texture degradation. The retained dataset contains 2,720 paired edits.
\item \textbf{Aligned rendering.} Each retained pair is rendered into source and edited orbital videos along identical camera trajectories, producing training triplets $(V_{\mathrm{src}},V_{\mathrm{edit}},c)$.
\end{enumerate}
Rendering both videos along the same trajectory separates editing-induced differences from camera-induced variation. Moreover, each target sequence depicts a single edited 3D asset, providing related observations of the intended change across the orbit. These paired videos supervise both modification and preservation, without manually annotated instruction-relevant frame labels. The router must therefore acquire view relevance through the effect of its conditioning decisions on the editing objective.

\subsubsection{Curriculum Grounding Optimization}
We adapt the pretrained video editor through trainable editing parameters $\theta$ and router parameters $\phi$. The curriculum operates on routing and gradient flow, and can be coupled to the backbone's native denoising objective. We present the objective in flow-matching notation. We construct a clean supervision video $V_{\mathrm{sup}}$ from the paired source and edited observations according to the editor's native training layout. The video VAE encoder $\operatorname{Enc}_{\mathrm{VAE}}$ produces the clean target $z_0=\operatorname{Enc}_{\mathrm{VAE}}(V_{\mathrm{sup}})$, while $\mathcal H_{\mathrm{src}}$ separately encodes the source-only conditioning available at inference. For a sampled timestep $t$ with noise level $\sigma_t\in[0,1]$, we draw standard Gaussian noise $\epsilon$ with the same shape as $z_0$ and construct the noisy latent $z_t$ and target velocity $v^*$:
\begin{equation}
 z_t=(1-\sigma_t)z_0+\sigma_t\epsilon,\qquad
 v^*=\epsilon-z_0.
\label{eq:review_flow_target}
\end{equation}
The velocity target is defined with respect to the noise level. Let $v_{\theta,\phi}$ denote the velocity predicted by the editor with learned routing, conditioned on $z_t$, $t$, source context $\mathcal H_{\mathrm{src}}$, and instruction $c$. The editing loss is
\begin{equation}
 \mathcal L_{\mathrm{edit}}(\theta,\phi)
 =\mathbb E\!\left[
 \left\|v_{\theta,\phi}(z_t,t,\mathcal H_{\mathrm{src}},c)-v^*\right\|_{\mathrm{mean}}^2
 \right].
\label{eq:review_edit_loss}
\end{equation}
Here, the expectation is over training triplets $(V_{\mathrm{src}},V_{\mathrm{edit}},c)$, sampled timesteps $t$, and noise $\epsilon$; $\|\cdot\|_{\mathrm{mean}}^2$ averages the squared error over content-video latent elements.

\paragraph{Teacher-forced initialization}
During cold start, the video editor uses a fixed set $\mathcal S_{\mathrm{prior}}$ of uniformly spaced latent frames and constant binary conditioning weights. We denote the resulting loss by $\mathcal L_{\mathrm{edit}}(\theta;\mathcal S_{\mathrm{prior}})$: it uses fixed routing in place of the router predictions in \cref{eq:review_edit_loss} and is independent of $\phi$. In a separate forward computation, prior supervision $\mathcal L_{\mathrm{pgs}}$ trains the router probabilities $p_f$ from \cref{eq:review_router_prob} to cover this set:
\begin{equation}
 \mathcal L_{\mathrm{pgs}}(\phi)
 =-\frac{1}{|\mathcal S_{\mathrm{prior}}|}
 \sum_{f\in\mathcal S_{\mathrm{prior}}}\log p_f.
\label{eq:review_prior_loss}
\end{equation}
Here, $|\mathcal S_{\mathrm{prior}}|$ is the number of prior frames. Frozen input embeddings confine this loss to the router parameters $\phi$. Stable view conditioning allows the editor to adapt while the router learns initial coverage of the orbit. This avoids a feedback loop in which unreliable routing and backbone adaptation reinforce the same early selections. The uniform prior provides temporary coverage supervision; instruction-dependent relevance is learned subsequently.

\paragraph{Prior annealing and joint learning}
Let $n$ denote training progress, with $n_0<n_1$ marking the start and end of prior annealing. The prior coefficient is
\begin{equation}
 \lambda(n)=\lambda_0\operatorname{clip}\!\left(
 \frac{n_1-n}{n_1-n_0},0,1\right).
\label{eq:review_schedule}
\end{equation}
Here, $\lambda_0$ is the initial prior weight, and $\operatorname{clip}(\cdot,0,1)$ bounds its argument to $[0,1]$. The cold-start objective $\mathcal L_{\mathrm{cold}}$ and joint objective $\mathcal L_{\mathrm{joint}}$ are
\begin{equation}
\begin{aligned}
 \mathcal L_{\mathrm{cold}}(\theta,\phi)
 &=\mathcal L_{\mathrm{edit}}(\theta;\mathcal S_{\mathrm{prior}})\\
 &\quad+\lambda(n)\mathcal L_{\mathrm{pgs}}(\phi),\\
 \mathcal L_{\mathrm{joint}}(\theta,\phi)
 &=\mathcal L_{\mathrm{edit}}(\theta,\phi).
\end{aligned}
\label{eq:review_stage_losses}
\end{equation}
For $n<n_1$, teacher-forced routing decouples the two loss terms: the editing loss updates $\theta$, while prior supervision updates $\phi$. Once $n\geq n_1$, we remove prior supervision and activate the predicted routing and straight-through weights in \cref{eq:review_ste}. The editing loss then jointly updates $\theta$ and $\phi$ via~\cref{eq:review_grounded_ca}.

The curriculum thus transitions from prior-supervised coverage to task-driven conditioning. Joint gradients refine routing according to its contribution to the intended edit, allowing learned correspondences to depart from the uniform prior.

\subsection{Rubric-Guided Policy Alignment}
\label{reward}
Paired denoising supervision trains the editor to reproduce synthesized examples, but does not directly score whether a sampled edit satisfies the instruction while preserving a coherent 3D object. \emph{Rubric-Guided Policy Alignment} (RPA) supplements this supervision with structured evaluation and reward-driven policy refinement. An output can follow the instruction in an exposed view while damaging unrelated regions or introducing implausible structure elsewhere. We therefore assess modification, preservation, and consistency jointly, and transfer these criteria to video-space feedback before~reconstruction.

\subsubsection{Rubric-Guided 3D Evaluation}
Our MLLM-based evaluator jointly inspects the source and edited objects using six orthographic views and the editing instruction. When localized evidence is insufficient, additional zoomed views support subsequent evaluation rounds. The evaluation considers five complementary criteria:
\begin{itemize}
\item \emph{Editing correctness}: whether the requested modification is applied to the specified content and location.
\item \emph{Unedited preservation}: whether unrelated shape, appearance, and object identity are retained.
\item \emph{Structural integrity}: whether the result contains disconnected, floating, or implausibly fused components.
\item \emph{Object-count consistency}: whether object and part counts agree with the source and any additions or deletions requested by the instruction.
\item \emph{Cross-view consistency}: whether geometry and appearance remain coherent across the observed viewpoints.
\end{itemize}
For criterion $k\in\{1,\ldots,5\}$, the ordinal rating from $0$ to $4$ is divided by $4$ to obtain a normalized score $s_k$. The overall 3D editing score $S_{\mathrm{3D}}$ is their mean:
\begin{equation}
 S_{\mathrm{3D}}=\frac{1}{5}\sum_{k=1}^{5}s_k.
\label{eq:review_3dscore}
\end{equation}
The rubric separates instruction fulfillment from collateral changes, so that leaving an object unchanged can receive a high preservation score but a low correctness score.

\subsubsection{Video-Space Reward}
For policy optimization, we use a single-pass vision-language model (VLM) assessment of uniformly sampled source frames and matching edited frames, together with the instruction and view-angle labels. Matching observations allows the evaluator to distinguish requested changes from unintended alterations, while angular labels provide context for interpreting differences across views. This procedure evaluates sampled video outputs without reconstructing a mesh for each candidate or requesting additional renders.

The video rubric operationalizes the editing objectives through instruction following, unedited preservation, large-scale structural rationality, countable-element accuracy, and structural rationality of back and occluded regions. The last criterion checks structural agreement across the observed views; it is a narrower proxy than a complete assessment of geometric and appearance consistency. The evaluator assigns \emph{Bad}, \emph{Poor}, \emph{Fair}, \emph{Good}, or \emph{Excellent}, mapped to $0$, $0.25$, $0.5$, $0.75$, and $1$, respectively. Let $s_k^{\mathrm{video}}$ denote the mapped score for criterion $k$. Their mean defines the reward $R$ for the source video $V_{\mathrm{src}}$, edited video $V_{\mathrm{edit}}$, and instruction $c$:
\begin{equation}
 R(V_{\mathrm{src}},V_{\mathrm{edit}},c)
 =\frac{1}{5}\sum_{k=1}^{5}s_k^{\mathrm{video}}.
\label{eq:review_reward}
\end{equation}
The shared rubric links policy feedback to the criteria used for 3D evaluation, while the video interface makes candidate assessment possible before mesh reconstruction. The adaptation is implemented through the evaluator's visual inputs and prompts. Its feedback concerns observable editing and structural errors; reconstructed-mesh quality remains subject to the subsequent reconstruction stage.

\subsubsection{Group-Relative Policy Optimization}
We use group-relative advantages, following the comparison principle of GRPO \cite{shao2024deepseekmath}, with an on-policy score-function update. For each source video and instruction, we sample $G$ edited videos using independent stochastic trajectories and evaluate the reward $R_i$ of each candidate $i\in\{1,\ldots,G\}$. Its normalized advantage $A_i$ is
\begin{equation}
 A_i=\frac{R_i-\mu_R}{s_R+\varepsilon},\qquad
 \mu_R=\frac{1}{G}\sum_{j=1}^{G}R_j.
\label{eq:review_advantage}
\end{equation}
Here, $\mu_R$ and $s_R$ are the group mean and population standard deviation of the rewards, and $\varepsilon>0$ is a small constant for numerical stability. Group-relative comparison emphasizes quality differences among edits of the same input, reducing sensitivity to reward variation across editing~tasks.

Stochastic denoising defines a video editing policy $\pi_\theta$ conditioned on the source video and instruction. Using the advantages $A_i$ from \cref{eq:review_advantage}, we minimize the alignment loss
\begin{equation}
 \mathcal L_{\mathrm{align}}=
 -\frac{1}{G|\mathcal T|}\sum_{i=1}^{G}\sum_{j\in\mathcal T}
 \operatorname{sg}(A_i)\ell_{\theta,j}^{(i)}.
\label{eq:review_policy_loss}
\end{equation}
Here, $\mathcal T$ is the set of stochastic transition indices used for optimization, $|\mathcal T|$ is its size, and $\ell_{\theta,j}^{(i)}$ is the latent-element-averaged log-probability of transition $j$ for candidate $i$ under $\pi_\theta$. The stop-gradient operator $\operatorname{sg}$ keeps the advantages fixed. Sampled transitions and advantages are treated as fixed during each on-policy update. The router and pretrained parameters remain frozen, while the editing adapters are updated.

The role of this stage is to connect the learned view-grounded editing policy to explicit 3D editing criteria. Candidates that better satisfy the rubric receive higher relative advantages, guiding the editor toward instruction adherence, unedited preservation, and coherent structure across views. This feedback complements paired supervision by evaluating the quality of sampled edits beyond their agreement with a synthesized training target.

\section{Experiments}
\setcounter{dbltopnumber}{1}
\renewcommand{\dbltopfraction}{0.9}
\renewcommand{\dblfloatpagefraction}{0.95}

We first describe the experimental setup in \cref{experimental_setups} and compare Pro3D-Editor++ with existing methods in \cref{section_comparison}. We then evaluate the contributions of Proactive View Grounding, Curriculum Grounding Learning, and Rubric-Guided Policy Alignment in \cref{section_ablation}. \Cref{section_grounding_analysis} examines the learned editing-view correspondences, and \cref{section_evaluator} evaluates the Rubric-Guided 3D Evaluator alongside human judgments.

\begin{table*}[!t]

\centering
\caption{Quantitative comparisons with state-of-the-art methods on our benchmark.}
\begin{tabular*}{\textwidth}{@{\extracolsep{\fill}}cccccccc}
\toprule
\multirow{2}{*}{Method} 
& \multicolumn{2}{c}{\textbf{\emph{Editing Controllability}}} 
& \multicolumn{3}{c}{\textbf{\emph{Unedited Preservation}}} 
& \multicolumn{2}{c}{\textbf{\emph{Editing Quality}}} \\
\cmidrule(lr){2-3}
\cmidrule(lr){4-6}
\cmidrule(lr){7-8}
& CLIP-T$\uparrow$
& DINO-I$\uparrow$ 
& PSNR$\uparrow$ 
& SSIM$\uparrow$
& LPIPS$\downarrow$
& FID$\downarrow$ 
& FVD$\downarrow$ \\
\midrule

Tailor3D \cite{qi2024tailor3d} 
& 0.2668 & 0.6050 & 32.38 & 0.9012 & 0.0309 & 107.7 & 2163.73 \\
TRELLIS \cite{xiang2025structured} 
& 0.2750 & 0.7142 & 33.89 & 0.9031 & 0.0307 & 68.05 & 1245.27 \\
MVEdit \cite{chen2024generic}
& 0.2794 & 0.7283 & 32.77 & 0.9241 & 0.0498 & 58.71 & 967.28 \\
Pro3D-Editor \cite{zheng2026pro3d}
& 0.2799 & 0.7431 & 33.01 & 0.9113 & 0.0394 & 54.32 & 656.14 \\
Nano3D \cite{ye2026nano3d} 
& 0.2801 & 0.7591 & 34.80 & 0.9246 & 0.0348 & 42.40 & 446.21 \\
\textbf{Pro3D-Editor++ (ours)} & \textbf{0.2905} & \textbf{0.7696} & \textbf{35.93} & \textbf{0.9461} & \textbf{0.0230} & \textbf{35.65} & \textbf{332.46} \\

\bottomrule
\end{tabular*}
\begin{tablenotes}
    \footnotesize
    \item \textbf{Quantitative comparison on our benchmark.} CLIP-T and DINO-I assess instruction alignment and reference similarity; PSNR, SSIM, and LPIPS measure unedited preservation; FID and FVD provide distributional comparisons of the rendered outputs. Pro3D-Editor++ achieves the best result on every reported metric. The relative improvements of 3.7\%, 25.1\%, and 15.9\% in CLIP-T, LPIPS, and FID are measured against Nano3D, TRELLIS, and Nano3D, respectively.
    \end{tablenotes}
\label{main_result}

\par\vspace{8pt}

    \centering
    \caption{Rubric-guided 3D editing scores under two evaluation models.}
    \label{editing_scores}
    \begin{threeparttable}
    \begin{tabular*}{\textwidth}{@{\extracolsep{\fill}}cccccccc}
    \toprule
    Method & Model & EC$\uparrow$ & UP$\uparrow$ & SI$\uparrow$ & OC$\uparrow$ & CC$\uparrow$ & $S_{\mathrm{3D}}\uparrow$ \\
    \midrule

    \multirow{2}{*}{Tailor3D}
    & Gemini-3.1-Pro
    & 0.4609 & 0.0521 & 0.1380 & 0.2500 & 0.1510 & 0.2104 \\
    \noalign{\vskip 2pt}
    \cdashline{2-8}
    \noalign{\vskip 2pt}
    & Qwen-3.6
    & 0.5781 & 0.1953 & 0.4531 & 0.5781 & 0.4714 & 0.4552 \\
    \midrule

    \multirow{2}{*}{TRELLIS}
    & Gemini-3.1-Pro
    & 0.1562 & 0.0443 & 0.6536 & 0.6328 & 0.6276 & 0.4229 \\
    \noalign{\vskip 2pt}
    \cdashline{2-8}
    \noalign{\vskip 2pt}
    & Qwen-3.6
    & 0.2240 & 0.0833 & 0.6771 & 0.7630 & 0.6641 & 0.4823 \\
    \midrule

    \multirow{2}{*}{MVEdit}
    & Gemini-3.1-Pro
    & 0.2083 & 0.1328 & 0.7161 & 0.7240 & 0.7604 & 0.5083 \\
    \noalign{\vskip 2pt}
    \cdashline{2-8}
    \noalign{\vskip 2pt}
    & Qwen-3.6
    & 0.3281 & 0.2448 &  0.7526 & 0.8125 & 0.6771 & 0.5630 \\
    \midrule

    \multirow{2}{*}{Nano3D}
    & Gemini-3.1-Pro
    & 0.4740 & 0.5677 & 0.7318 & 0.8594 & 0.7448 & 0.6755 \\
    \noalign{\vskip 2pt}
    \cdashline{2-8}
    \noalign{\vskip 2pt}
    & Qwen-3.6
    & 0.6328 & 0.7031 & 0.8750 & 0.9115 & 0.8255 & 0.7896 \\
    \midrule

    \multirow{2}{*}{\textbf{Pro3D-Editor++ (ours)}}
    & Gemini-3.1-Pro
    & \textbf{0.7292}
    & \textbf{0.5885}
    & \textbf{0.7344}
    & \textbf{0.8828}
    & \textbf{0.7708}
    & \textbf{0.7411} \\
    \noalign{\vskip 2pt}
    \cdashline{2-8}
    \noalign{\vskip 2pt}
    & Qwen-3.6
    & \textbf{0.7995}
    & \textbf{0.8125}
    & \textbf{0.8932}
    & \textbf{0.9193}
    & \textbf{0.8906}
    & \textbf{0.8630} \\

    \bottomrule
    \end{tabular*}

    \begin{tablenotes}
    \footnotesize
    \item \textbf{Rubric-guided 3D evaluation.} We use Gemini-3.1-Pro and Qwen-3.6-35B-A3B to assess editing correctness (EC), unedited preservation (UP), structural integrity (SI), object-count consistency (OC), and cross-view consistency (CC). The aggregate score $S_{\mathrm{3D}}$ is the mean of the five scores. Both evaluators give Pro3D-Editor++ the highest score on every criterion and yield the same aggregate method ranking.
    \end{tablenotes}
    \end{threeparttable}

\end{table*}

\begin{figure*}[!t]
\centering
\includegraphics[width=\textwidth,height=0.99\textheight,keepaspectratio]{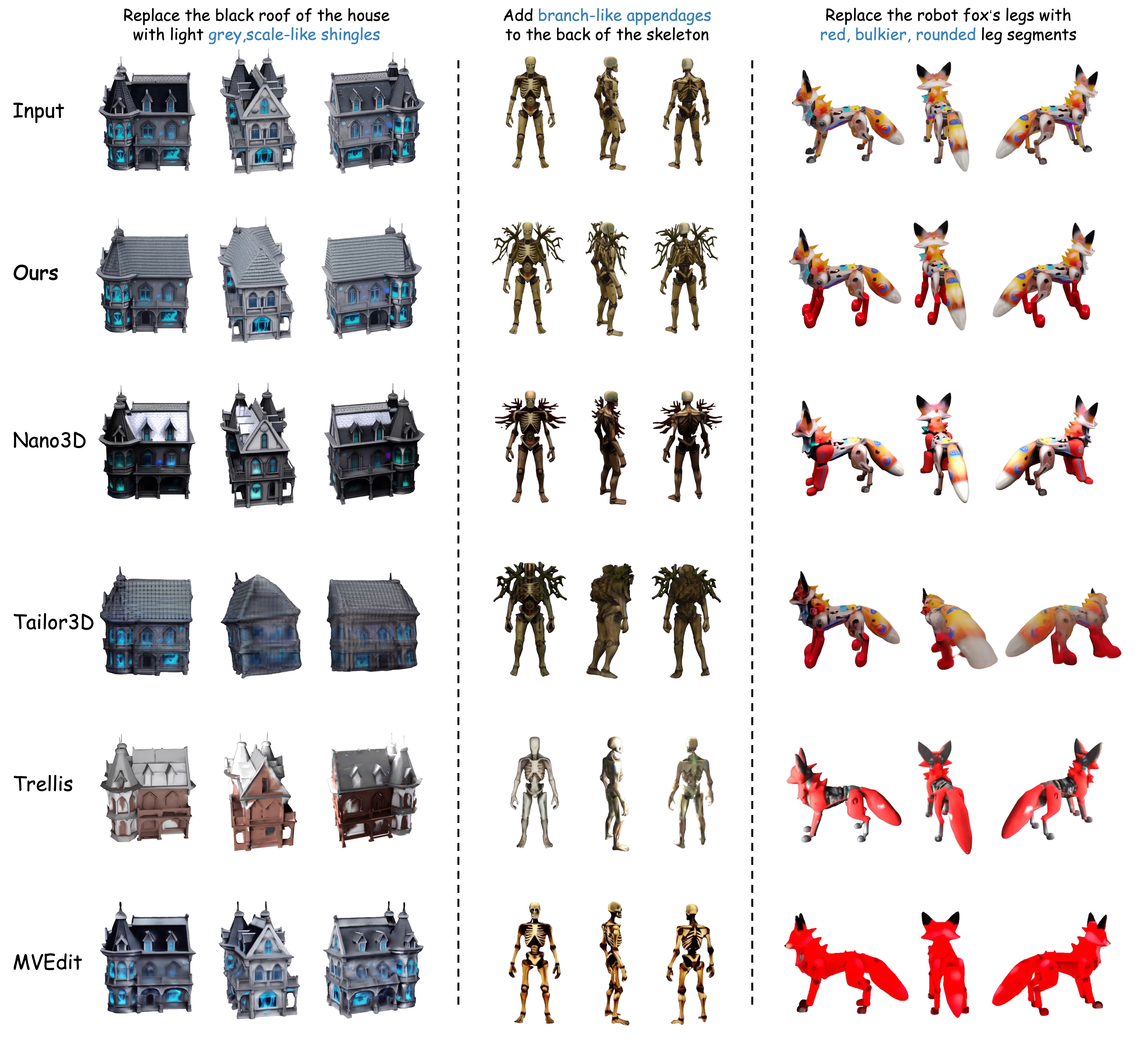}
\caption{\textbf{Qualitative comparison on our benchmark.} Pro3D-Editor++ more accurately localizes the requested changes while retaining unrelated content across views. The comparisons illustrate incomplete edits, such as the unchanged hind legs in Nano3D's result, and unintended changes outside the target region in competing results.}
\label{qualitative_comparision}
\end{figure*}

\subsection{Experimental Setup}
\label{experimental_setups}

\subsubsection{Implementation Details}
We instantiate Pro3D-Editor++ with Wan2.1-VACE-1.3B \cite{jiang2025vace} and pretrained ReCo editing adapters \cite{zhang2025region}. Each orbital video contains 81 frames, sampled at $4.5^\circ$ azimuth intervals, and is compressed into 21 latent frames by the video VAE. Following ReCo, source and target frames are concatenated along the width dimension. VACE receives the source half as visual context and a layout mask marking the target half for generation; this mask specifies the video layout rather than an object-specific editing region. The edited half is extracted after decoding.

The router's query/key projections and root-mean-square (RMS) normalization parameters are initialized from the first DiT block's cross-attention. The router operates on embedded noisy latents once per denoising step, with its decisions shared across the DiT blocks. We select $K=6$ latent frames, using $\mathcal S_{\mathrm{prior}}=\{1,5,9,13,17,21\}$ during cold start. The instruction- and empty-text-conditioned attention branches share parameters. The backbone and pretrained ReCo adapters remain frozen. Additional low-rank adaptation (LoRA) \cite{hu2021lora} adapters, with rank and scaling factor both set to 128, constitute the trainable editing parameters $\theta$, while $\phi$ denotes the router parameters.

Training is conducted on 8 NVIDIA H20 GPUs at a video resolution of $832\times480$. The learning rates are $5\times10^{-5}$ for the LoRA parameters and $1\times10^{-4}$ for the router. During Curriculum Grounding Learning, the prior coefficient is initialized to $\lambda_0=1.0$, held constant for the first 12k training steps, and linearly annealed to zero over the next 2k steps. Joint optimization then continues for a further 12k steps without prior supervision.

For Rubric-Guided Policy Alignment, we use group-relative updates with stochastic differential equation (SDE) sampling over 60 optimization steps and a group size of $G=8$. Each candidate is sampled with 15 transitions, and the final two stochastic transitions are replayed for gradient estimation. At inference time, we use 50 denoising steps. We apply a single on-policy score-function update through the stochastic transition means; the deterministic final transition is excluded. The video evaluator uses Gemini-3.1-Pro-Preview to assess four uniformly sampled source frames and four matching edited frames. Only the additional LoRA parameters are updated; the router and pretrained parameters remain frozen. The edited orbital video is reconstructed using the off-the-shelf ReconViaGen \cite{chang2026reconviagen} pipeline without modification.

\subsubsection{Training Dataset}
Using the data construction pipeline in \cref{data_construction_pipeline}, we synthesize 2,720 paired source and edited 3D assets from a high-quality subset of Objaverse \cite{deitke2023objaverse}. Each pair is rendered along matching camera trajectories to provide aligned orbital-video supervision. The camera orbits around the object center at a fixed elevation of approximately $10^\circ$, with an azimuth interval of $4.5^\circ$. This paired supervision supports the adaptation of the pretrained video editor to instruction-guided 3D object editing.

\subsubsection{Test Datasets}
Our benchmark contains 96 objects randomly sampled from the Nano3D dataset. For each object, we render four canonical views (front, back, left, and right) and use Qwen2.5-VL to generate editing instructions following the instruction generation protocol used for our training data. We additionally evaluate on Edit3D-Benchmark \cite{li2026voxhammer}. The instructions cover addition, deletion, and replacement, with replacement encompassing part and style replacement. Although Edit3D-Benchmark provides explicit 3D editing masks, Pro3D-Editor++ takes only the source object and editing instruction as input and does not use these masks for editing.

\subsubsection{Evaluation Metrics}
We evaluate three core dimensions: \emph{editing controllability}, \emph{unedited preservation}, and \emph{editing quality}, complemented by holistic and human assessments. For editing controllability, CLIP-T \cite{radford2021learning} measures alignment between edited views and the instruction, while DINO-I \cite{caron2021emerging} measures visual similarity to an edited reference image. For unedited preservation, we compute PSNR, SSIM \cite{wang2004image}, and LPIPS \cite{zhang2018unreasonable} on editing-invariant regions, using binarized pixel-wise difference masks with an intensity threshold of 20 on our benchmark and ground-truth masks on Edit3D-Benchmark. These masks are used for evaluation.

For editing quality, we report FID \cite{heusel2017gans} and FVD \cite{unterthiner2018towards} between rendered observations of the original and edited assets. We interpret these distributional measures together with qualitative results and holistic assessments. GPTEval3D evaluates text-asset alignment, 3D plausibility, and texture details. Our Rubric-Guided 3D Evaluator additionally examines editing correctness, unedited preservation, structural integrity, object-count consistency, and cross-view consistency, as defined in \cref{reward}.

\begin{table*}[!t]
\centering
\caption{Quantitative comparisons with existing methods on Edit3D-Benchmark.}
\begin{tabular*}{\textwidth}{@{\extracolsep{\fill}}cccccccc}
\toprule
\multirow{2}{*}{Method} 
& \multicolumn{2}{c}{\textbf{\emph{Editing Controllability}}} 
& \multicolumn{3}{c}{\textbf{\emph{Unedited Preservation}}} 
& \multicolumn{2}{c}{\textbf{\emph{Editing Quality}}} \\
\cmidrule(lr){2-3}
\cmidrule(lr){4-6}
\cmidrule(lr){7-8}
& CLIP-T$\uparrow$
& DINO-I$\uparrow$ 
& PSNR$\uparrow$ 
& SSIM$\uparrow$
& LPIPS$\downarrow$
& FID$\downarrow$ 
& FVD$\downarrow$ \\
\midrule
    
    TRELLIS \cite{xiang2025structured} 
    & 0.2688 & 0.8451 & 27.96 & 0.9348 & 0.0573 & 40.75 & 578.22 \\
    Nano3D \cite{ye2026nano3d} 
    & 0.2861 & 0.8733 & 29.80 & 0.9406 & 0.0455 & 39.12 & 451.69 \\
    VoxHammer \cite{li2026voxhammer}
    & 0.2874 & 0.8901 & 30.92 & 0.9457 & 0.0415 & 38.42 & 432.43 \\
    \textbf{Pro3D-Editor++ (ours)} & \textbf{0.2893} & \textbf{0.8943} & \textbf{31.30} & \textbf{0.9505} & \textbf{0.0384} & \textbf{36.86} & \textbf{417.53} \\
    
    \bottomrule
    \end{tabular*}
    \begin{tablenotes}
        \footnotesize
        \item \textbf{Quantitative comparison on Edit3D-Benchmark.} Pro3D-Editor++ achieves the best scores across the seven reported metrics. Our method uses the source object and editing instruction without an explicit 3D editing mask.
        \end{tablenotes}
    \label{edit3d}
\end{table*}

\begin{figure*}[!t]
\centering
\includegraphics[width=1.0\linewidth]{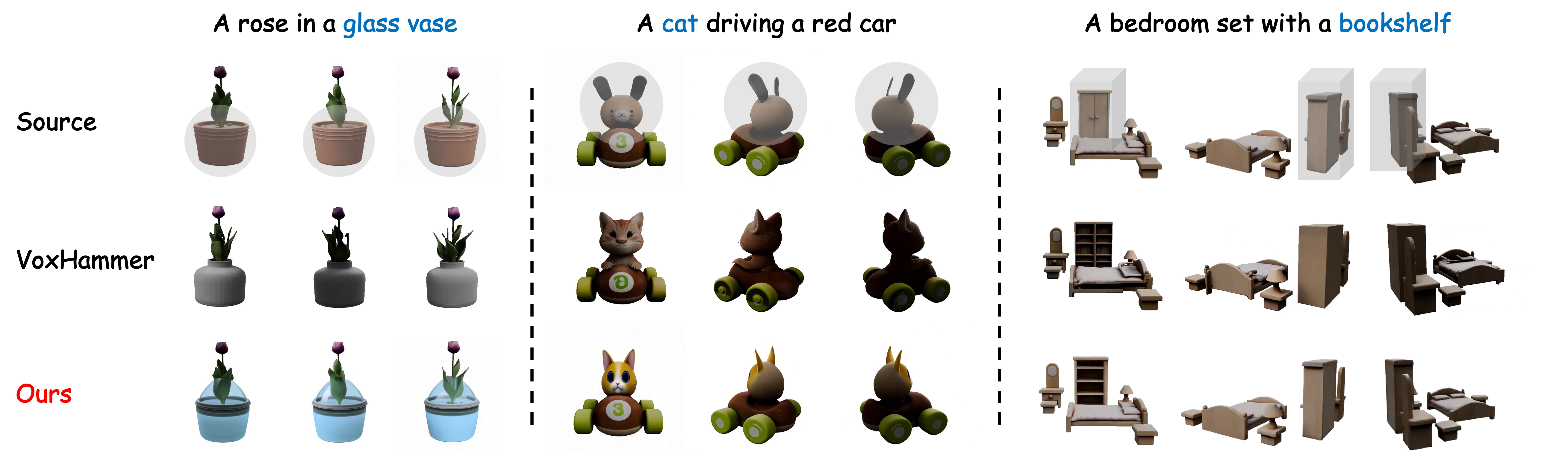}
\caption{\textbf{Qualitative comparison on Edit3D-Benchmark.} Without an explicit 3D editing mask, Pro3D-Editor++ achieves more accurate edits than mask-guided VoxHammer in the displayed examples.}
\label{qualitative_comparision_edit3d}
\end{figure*}

\begin{figure*}[!t]
\centering
\includegraphics[width=1.0\linewidth]{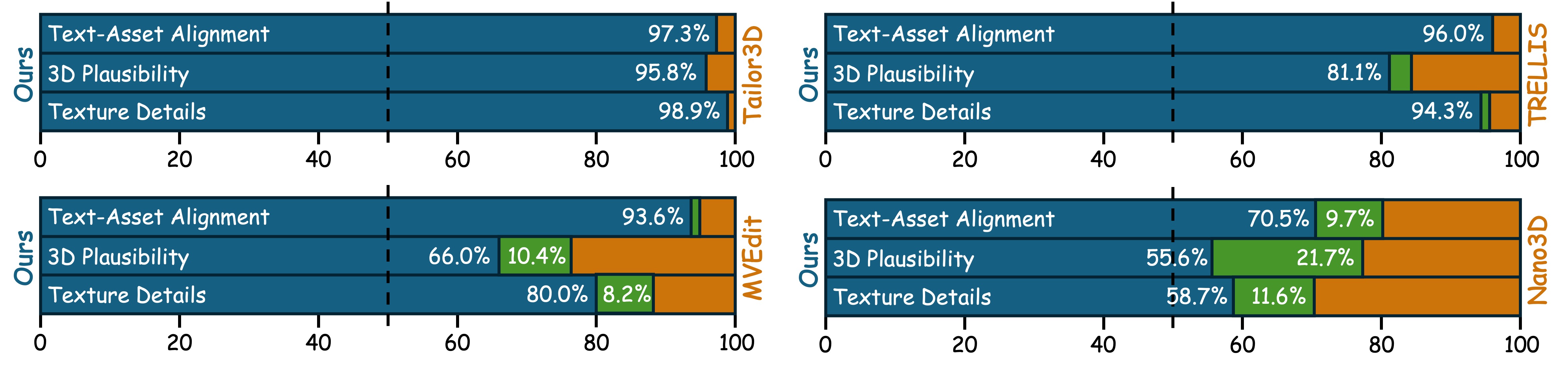}
\caption{\textbf{Pairwise comparisons using GPTEval3D \cite{wu2024gpt}.} {\setlength{\fboxsep}{1pt}\protect\colorbox[RGB]{21,95,130}{\textcolor{white}{\strut Blue}}, \protect\colorbox[RGB]{204,116,10}{\textcolor{white}{\strut orange}}, and \protect\colorbox[RGB]{71,150,41}{\textcolor{white}{\strut green}}} segments represent preferences for Pro3D-Editor++, preferences for the competing method, and ties, respectively. All outcomes are included. Pro3D-Editor++ receives preference rates above 50\% across text-asset alignment, 3D plausibility, and texture details against each compared method.}
\label{gpteval3d}
\end{figure*}

\subsection{Comparison with State-of-the-Art Methods}
\label{section_comparison}

\subsubsection{Quantitative Comparison on Our Benchmark}
\Cref{main_result} compares Pro3D-Editor++ with Tailor3D, TRELLIS, MVEdit, Pro3D-Editor, and Nano3D. Our method achieves the best results across all seven metrics, with simultaneous improvements in editing controllability, unedited preservation, and editing quality. CLIP-T increases from Nano3D's 0.2801 to 0.2905, a relative improvement of 3.7\%. LPIPS decreases from TRELLIS's 0.0307 to 0.0230, a reduction of 25.1\%. FID decreases from Nano3D's 42.40 to 35.65, a reduction of 15.9\%. These gains are measured against the best-performing baseline for each metric. The highest DINO-I, PSNR, and SSIM, together with the lowest FVD, further support the effectiveness of the complete framework across the evaluated~dimensions.

\subsubsection{Qualitative Comparison on Our Benchmark}
As shown in \cref{qualitative_comparision}, Pro3D-Editor++ performs localized modifications while retaining the surrounding content across views. The comparisons illustrate the two failure modes discussed in the introduction. Incomplete changes, such as the unmodified hind legs of the fox in Nano3D's result, exemplify under-propagation. Changes extending beyond the intended target, such as TRELLIS turning the entire fox red, exemplify over-propagation. Other failures include altered window counts in Nano3D's result and substantial changes to the original skeleton's appearance in Tailor3D's result. Our results better retain the intended scope of the modification while preserving object structure and appearance across views.

\begin{figure*}[!t]
\centering
\includegraphics[width=1.0\linewidth]{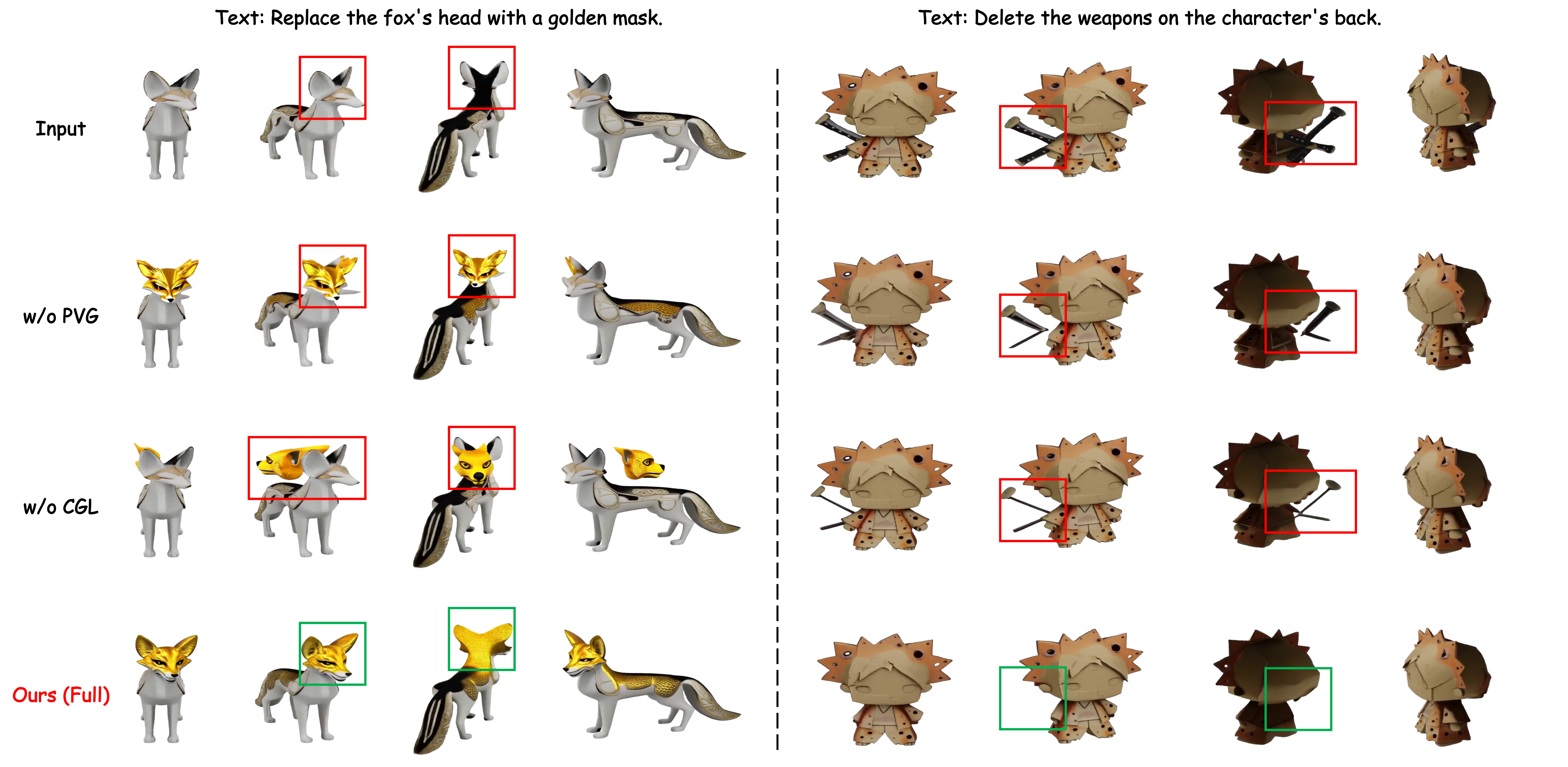}
\caption{\textbf{Qualitative component ablations.} Without PVG, direct instruction conditioning is applied to every latent frame, producing artifacts such as an additional fox face on the back. Without the CGL optimization strategy, the requested change is misplaced on the fox's back while its front remains unchanged. The full model more accurately localizes the requested changes in the displayed examples.}
\label{absolution_1}
\end{figure*}

\begin{table}
    \centering
    \caption{Quantitative ablation study of the proposed components.}
    \begin{threeparttable}
    \begin{tabular*}{\columnwidth}{@{\extracolsep{\fill}}lcccc}
    \toprule
    Method & CLIP-T$\uparrow$ & DINO-I$\uparrow$ & PSNR$\uparrow$ & FID$\downarrow$ \\
    \midrule
    w/o PVG
    & 0.2806 & 0.7606 & 34.76 & 40.44 \\
    w/o CGL
    & 0.2865 & 0.7691 & 34.85 & 39.65 \\
    w/o RPA
    & 0.2899 & 0.7688 & 35.12 & 35.79 \\
    \textbf{Ours (full)}
    & \textbf{0.2905} & \textbf{0.7696} & \textbf{35.93} & \textbf{35.65} \\
    \bottomrule
    \end{tabular*}

    \begin{tablenotes}
    \footnotesize
    \item \textbf{Component ablations.} Removing Proactive View Grounding (PVG), Curriculum Grounding Learning (CGL), or Rubric-Guided Policy Alignment (RPA) reduces performance on each reported metric. The CGL ablation retains the same training data and examines the optimization strategy.
    \end{tablenotes}
    \end{threeparttable}
    
    \label{qualitative_absolution_1}
\end{table}

\begin{table}
    \centering
    \caption{Comparison of our training dataset with Nano3D.}
    \begin{threeparttable}
    \begin{tabular*}{\columnwidth}{@{\extracolsep{\fill}}lcccc}
    \toprule
    Dataset & CLIP-T$\uparrow$ & DINO-I$\uparrow$ & PSNR$\uparrow$ & FID$\downarrow$ \\
    \midrule
    Nano3D
    & 0.2729 & 0.8539 & 21.94 & 116.94 \\
    \textbf{Ours}
    & \textbf{0.2738} & \textbf{0.8589} & \textbf{23.41} & \textbf{98.81} \\
    \bottomrule
    \end{tabular*}

    \begin{tablenotes}
    \footnotesize
    \item \textbf{Comparison between our training dataset and Nano3D.} Our training dataset exhibits higher CLIP-T, DINO-I, and PSNR, together with a lower FID, characterizing the paired supervision used to train our editor.
    \end{tablenotes}
    \end{threeparttable}
    
    \label{data_compare}
\end{table}

\subsubsection{Comparison on Edit3D-Benchmark}
On Edit3D-Benchmark, Pro3D-Editor++ achieves the best scores across all seven metrics in \cref{edit3d}. It attains a CLIP-T of 0.2893, LPIPS of 0.0384, and FID of 36.86, extending the improvements observed on our benchmark to a second evaluation dataset. The qualitative comparisons in \cref{qualitative_comparision_edit3d} show that our method localizes and edits the requested regions directly from the instruction. These results are obtained without supplying an explicit 3D editing mask to Pro3D-Editor++.

\subsubsection{Holistic Comparison with GPTEval3D}
\Cref{gpteval3d} reports pairwise comparisons of text-asset alignment, 3D plausibility, and texture details. For each criterion, three independent agents judge whether our result is better, the competing result is better, or the two are comparable. The figure displays the proportions of all three outcomes, including ties. Pro3D-Editor++ receives preference rates above 50\% across all three criteria against each compared method, exceeding 95\% against Tailor3D. These assessments complement the conventional metrics by examining instruction alignment, plausible object structure, and texture detail in the edited assets.

\subsubsection{Runtime Comparison}
Pro3D-Editor++ reduces editing time from approximately 90 minutes in our conference version to 15 minutes per object, achieving a $6\times$ speedup while improving editing controllability, unedited preservation, and editing quality. Existing baselines require approximately 0.5--5 minutes per edit. Our framework targets applications that prioritize precise modifications, faithful unedited preservation, and cross-view consistency, with moderate latency requirements. The simultaneous improvements in \cref{main_result,edit3d} support this emphasis on editing quality, while the substantial acceleration over our conference version reduces the associated computational cost. Since video diffusion sampling accounts for most of the runtime, adapting few-step distillation or compatible acceleration LoRA adapters to our video editor offers a promising direction for further acceleration.

\begin{figure*}[!t]
\centering
\includegraphics[width=1.0\linewidth]{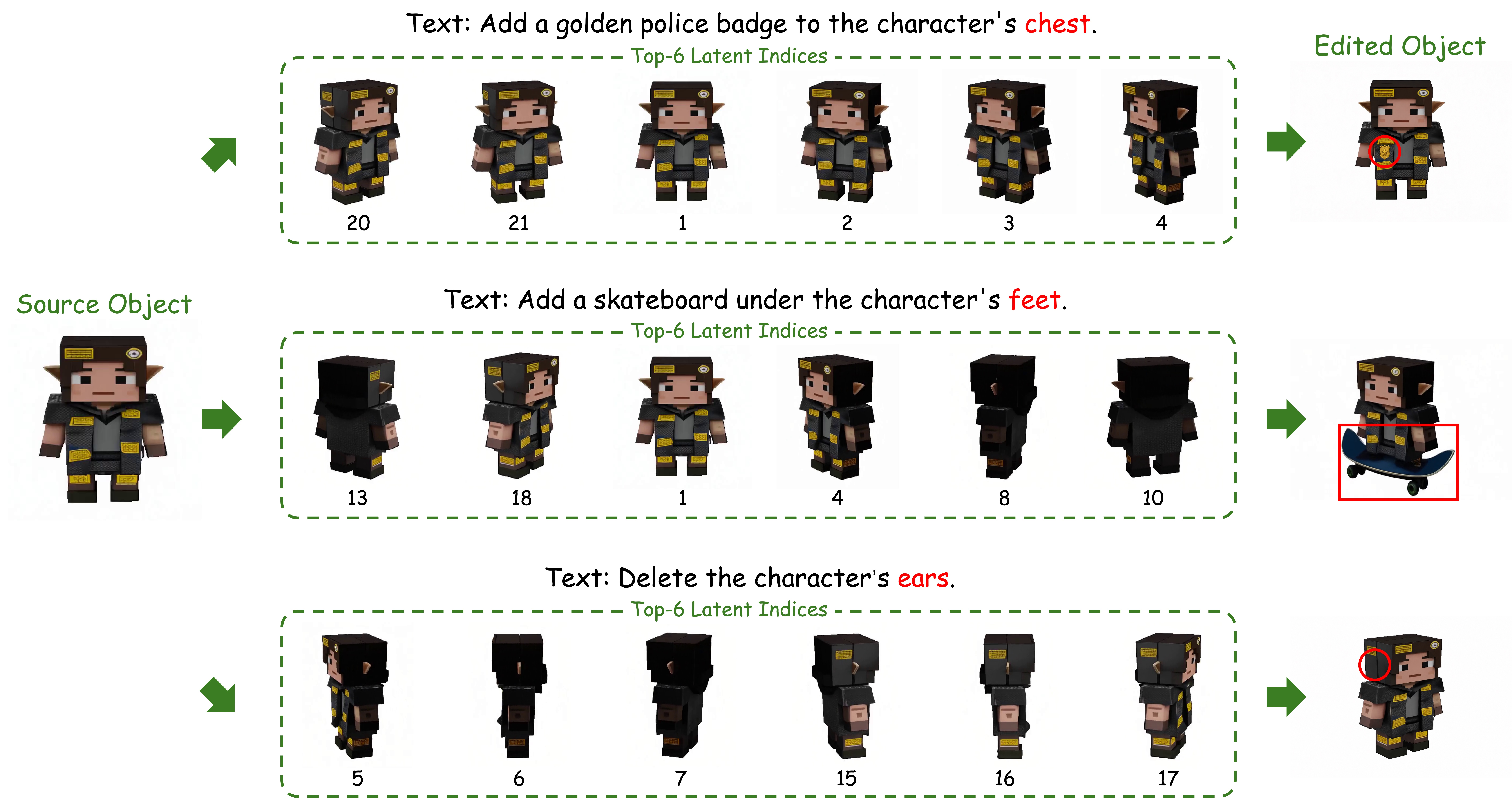}
\caption{\textbf{Visualization of instruction-adaptive Proactive View Grounding.} We hold the source object and camera trajectory fixed while varying only the editing instruction to target different object regions. The View Grounding Router adaptively selects different Top-6 latent indices for each instruction, demonstrating instruction-dependent view grounding.}
\label{absolution_2}
\end{figure*}

\begin{table}[t]
    \centering
    \setlength{\tabcolsep}{4.5pt} 
    \caption{Comparison of view-conditioning strategies.}
    \begin{threeparttable}
    \begin{tabular*}{\columnwidth}{@{\extracolsep{\fill}}lcccc}
    \toprule
    Method & CLIP-T$\uparrow$ & DINO-I$\uparrow$ & PSNR$\uparrow$ & FID$\downarrow$ \\
    \midrule
    Fixed-view conditioning 
    & 0.2822 & 0.7655 & 34.99 & 36.32 \\
    Random-view conditioning 
    & 0.2791 & 0.7400 & 32.87 & 43.01 \\
    Pretrained-attention routing 
    & 0.2786 & 0.7321 & 32.64 & 43.87 \\
    All-view conditioning 
    & 0.2806 & 0.7606 & 34.76 & 40.44 \\
    \textbf{Ours (learned routing)}
    & \textbf{0.2905} & \textbf{0.7696} & \textbf{35.93} & \textbf{35.65} \\
    \bottomrule
    \end{tabular*}

    \begin{tablenotes}
    \footnotesize
    \item \textbf{View-conditioning strategies.} Learned routing achieves the best result across all four metrics. All-view conditioning corresponds to the w/o PVG variant in \cref{qualitative_absolution_1}.
    \end{tablenotes}
    \end{threeparttable}
    
    \label{qualitative_absolution_2}
\end{table}

\begin{table}[t]
    \centering
    \caption{User study results comparing different 3D editing methods.}
    \begin{threeparttable}
    \begin{tabular*}{\columnwidth}{@{\extracolsep{\fill}}lccc}
    \toprule
    Method & Ctrl.$\downarrow$ & UP$\downarrow$ & EQ$\downarrow$ \\
    \midrule
    \textbf{Pro3D-Editor++ (ours)} 
    & \textbf{1.07} & \textbf{1.11} & \textbf{1.16} \\
    Nano3D
    & 1.94 & 1.91 & 1.87 \\
    MVEdit
    & 4.36 & 3.22 & 3.61 \\
    TRELLIS
    & 4.64 & 4.56 & 3.37 \\
    Tailor3D 
    & 2.99 & 4.20 & 4.99 \\
    \bottomrule
    \end{tabular*}

    \begin{tablenotes}
    \footnotesize
    \item \textbf{Human evaluation.} Twenty participants rank five methods on five test cases. Ctrl., UP, and EQ denote editing controllability, unedited preservation, and editing quality. Values are average ranks from 1 to 5; lower is better. Pro3D-Editor++ ranks first in all three dimensions.
    \end{tablenotes}
    \end{threeparttable}
    
    \label{user_study}
\end{table}

\subsection{Ablation Studies}
\label{section_ablation}
We examine the three components in the same order as the method: the grounding architecture, its learning strategy, and subsequent policy alignment. \Cref{qualitative_absolution_1} reports the corresponding changes in controllability, preservation, and quality.

\subsubsection{Proactive View Grounding}
Without Proactive View Grounding (PVG), all latent frames receive direct instruction conditioning. With PVG, instruction conditioning is restricted to selected frames, while the remaining frames receive empty-text conditioning and can still change through cross-view interactions. The comparison therefore tests whether intent-dependent allocation of direct guidance improves editing beyond conditioning every frame on the same instruction.

In \cref{absolution_1}, removing PVG produces an additional fox face on the back of the object, illustrating over-propagation. The weapon behind the character is also only partially removed, illustrating incomplete editing. The full model avoids these artifacts in the displayed examples. These complementary failures show that directly conditioning every view neither prevents unintended changes nor guarantees complete edits. This observation motivates the distinct roles of routing and propagation: the router determines where direct guidance is applied, while the video backbone coordinates modifications across views. Empty-text conditioning on the remaining frames preserves this propagation pathway, allowing edits to extend beyond the directly conditioned frames when required by the object structure.

Quantitatively, removing PVG reduces CLIP-T from 0.2905 to 0.2806 and PSNR from 35.93 to 34.76, while increasing FID from 35.65 to 40.44. The simultaneous gains in instruction alignment and unedited preservation support the intended role of PVG: concentrating direct guidance on relevant views can improve the requested modification while reducing collateral changes. These findings support coupling intent-dependent guidance with cross-view propagation.

\begin{figure*}[!t]
\centering
\includegraphics[width=1.0\linewidth]{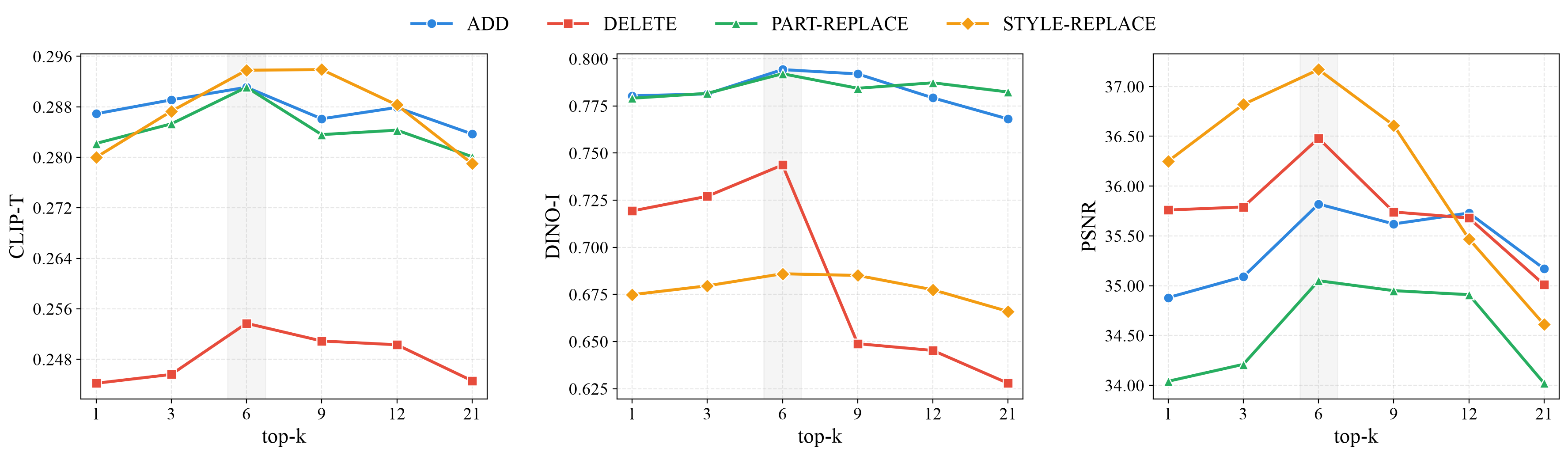}
\caption{\textbf{Effect of the selection budget $K$.} We vary the number of directly conditioned latent frames for addition, deletion, part replacement, and style replacement. A budget of $K=6$ provides a favorable overall balance across CLIP-T, DINO-I, and PSNR.}
\label{absolution_3}
\end{figure*}

\begin{figure}[t]
  \centering
  \includegraphics[width=1.0
  \linewidth]{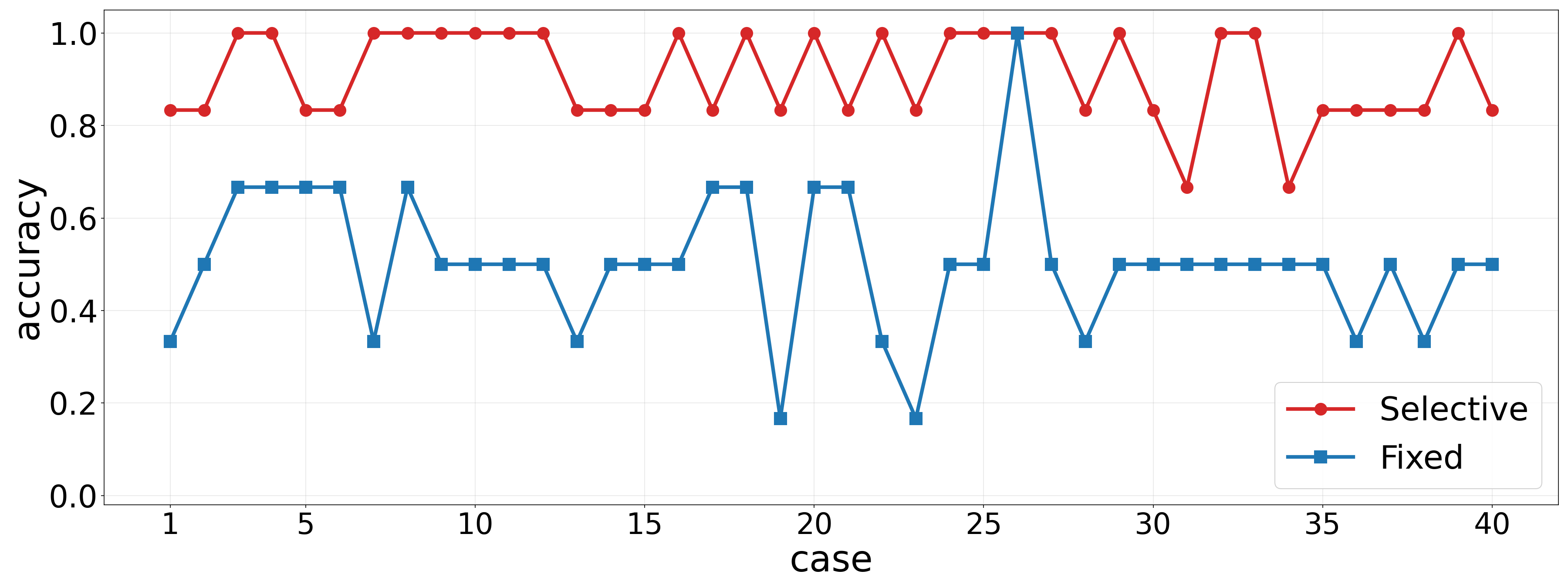}
  \caption{\textbf{Frame-selection accuracy across 40 test cases.} The red curve shows learned routing (Selective), and the blue curve shows fixed-view conditioning (Fixed). The comparison measures agreement with manually annotated editing-relevant latent frames.}
\label{frame_accuracy}
\end{figure}

\subsubsection{Curriculum Grounding Learning}
Curriculum Grounding Learning (CGL) combines paired orbital-video supervision with staged optimization. To study the optimization strategy, we retain the same cold-start dataset and compare the full model with the variant trained without CGL. In \cref{absolution_1}, the latter places the requested golden appearance on the fox's back while leaving the front unchanged, and fails to fully remove the weapon behind the character. These outcomes are consistent with unreliable editing-view correspondences. The complete curriculum yields more accurately localized modifications in these examples.

Removing CGL reduces PSNR from 35.93 to 34.85, a decrease of 1.08~dB, and increases FID from 35.65 to 39.65. Since both variants use the same paired supervision, these differences support the contribution of the learning strategy beyond the availability of training data. The curriculum is designed to decouple early backbone adaptation from unreliable routing: fixed view priors provide initial coverage while the editor learns orbital-video editing, after which joint optimization refines routing using the editing objective. The improved localization and preservation are consistent with this rationale for learning editing-view correspondences in stages. This ablation evaluates the curriculum as a whole, without isolating the contribution of each training stage.

We separately assess the paired data in \cref{data_compare}. Compared with Nano3D, our training dataset has higher CLIP-T, DINO-I, and PSNR and lower FID under the reported evaluation. This comparison characterizes the synthesized supervision, whereas the fixed-data ablation above examines the effect of curriculum optimization. Together, they address the data and learning aspects of CGL.

\subsubsection{Rubric-Guided Policy Alignment}
RPA refines the editing policy using rubric-based video rewards. In \cref{qualitative_absolution_1}, removing RPA reduces CLIP-T from 0.2905 to 0.2899, DINO-I from 0.7696 to 0.7688, and PSNR from 35.93 to 35.12, while increasing FID from 35.65 to 35.79. Alignment improves all four metrics, including a 0.81~dB PSNR gain, supporting rubric-guided feedback as a complement to paired supervision. The gains in CLIP-T and FID are modest.

\subsection{Analysis of Intent-Dependent View Grounding}
\label{section_grounding_analysis}

\subsubsection{Instruction-Dependent Routing}
\Cref{absolution_2} holds the source object and camera trajectory fixed while varying the instruction. Adding a police badge to the chest selects predominantly front-facing views; removing the ears favors side views; and adding a skateboard under the feet produces a more distributed selection. These examples show that the selected latent views change with the editing target within the same rendered trajectory. This directly illustrates the distinction in \cref{overall_framework} between defining the candidate observations and learning where to apply editing guidance.

\subsubsection{Comparison of View-Conditioning Strategies}
\Cref{qualitative_absolution_2} compares five strategies. \emph{Fixed-view conditioning} always selects the six latent indices $\{1,5,9,13,17,21\}$. \emph{Random-view conditioning} randomly selects six indices for each input. \emph{Pretrained-attention routing} pools pretrained attention responses to select frames without fine-tuning the router. \emph{All-view conditioning} directly conditions all latent frames on the instruction and corresponds to the w/o PVG variant. Our learned routing achieves the best scores across the four reported metrics, supporting learned view selection over fixed, random, and pretrained-attention strategies.

\subsubsection{Effect of the Selection Budget}
\Cref{absolution_3} varies the number $K$ of selected latent frames across addition, deletion, part replacement, and style replacement. This budget controls how many frames receive direct instruction conditioning; the full latent sequence remains available for cross-view interaction. Increasing $K$ from 1 to 6 improves CLIP-T, DINO-I, and PSNR across the four scenarios, supporting the need to expose multiple relevant views to editing guidance. With a small budget, guidance may be concentrated on too few observations to fully specify the intended modification.

Beyond $K=6$, the metrics generally decline, although individual curves show local fluctuations. At $K=21$, every latent frame receives direct instruction conditioning, and all three metrics are lower than at $K=6$ in each scenario. This comparison supports selective conditioning even when the full view sequence is retained. Larger budgets may extend direct guidance to less relevant views, increasing the risk of unintended changes. This balance between relevant-view coverage and localized guidance motivates $K=6$.

\subsubsection{Agreement with Annotated Relevant Views}
We select 40 test cases with clearly viewpoint-specific editing targets and manually annotate their editing-relevant latent frames using the orbital videos and instructions. \Cref{frame_accuracy} compares the reported frame-selection accuracy of learned routing with the fixed six-view selection. Learned routing achieves higher overall agreement with these annotations, providing evidence that its selected views better expose the requested target regions. This analysis complements the editing metrics by examining the editing-view correspondences themselves.

\subsection{Evaluation of the Rubric-Guided 3D Evaluator}
\label{section_evaluator}

\subsubsection{Results across Evaluation Models}
\Cref{editing_scores} instantiates our Rubric-Guided 3D Evaluator with Gemini-3.1-Pro and Qwen-3.6-35B-A3B. Each evaluator jointly considers the source object, edited object, and instruction across the five criteria defined in \cref{reward}. Pro3D-Editor++ receives the highest score on every criterion under both models, with aggregate scores $S_{\mathrm{3D}}$ of 0.7411 and 0.8630, respectively. Despite differences in absolute scores, both evaluators produce the same aggregate method ranking. Their assessments complement conventional metrics by distinguishing requested edits from unintended changes and assessing structural and cross-view defects.

\subsubsection{Comparison with Human Judgments}
We recruit 20 participants to rank five methods on five test cases according to editing controllability, unedited preservation, and editing quality. \Cref{user_study} reports average ranks, with lower values indicating better results. Pro3D-Editor++ ranks first, with mean ranks of 1.07 for controllability, 1.11 for preservation, and 1.16 for quality.

Human rankings for controllability and preservation match the corresponding evaluator rankings for editing correctness and unedited preservation under both models. Human judgments also rank Pro3D-Editor++ first in editing quality, consistent with its highest aggregate rubric score. This supports agreement at the method level without equating the three human evaluation dimensions with the five rubric criteria.

\section{Conclusion}
We present Pro3D-Editor++, which reframes text-guided 3D editing as orbital video editing and establishes editing-view correspondences through proactive view grounding. Its View Grounding Router and View Grounding Attention selectively apply instruction conditioning to relevant views, while video priors support consistent cross-view propagation. Curriculum Grounding Learning stabilizes the acquisition of these correspondences, and Rubric-Guided Policy Alignment complements paired supervision with feedback on editing correctness, preservation, and structural consistency. Extensive experiments demonstrate simultaneous improvements in editing controllability, unedited preservation, and editing quality over state-of-the-art methods, supporting proactive view grounding as an effective approach to precise and consistent 3D editing.

{
\bibliographystyle{IEEEtran}
\bibliography{egbib,additional_refs}
}

\makeatletter
\def\@IEEEBIOskipN{10pt}
\makeatother
\begin{IEEEbiography}
[{\includegraphics[width=1in,height=1.25in,clip,keepaspectratio]{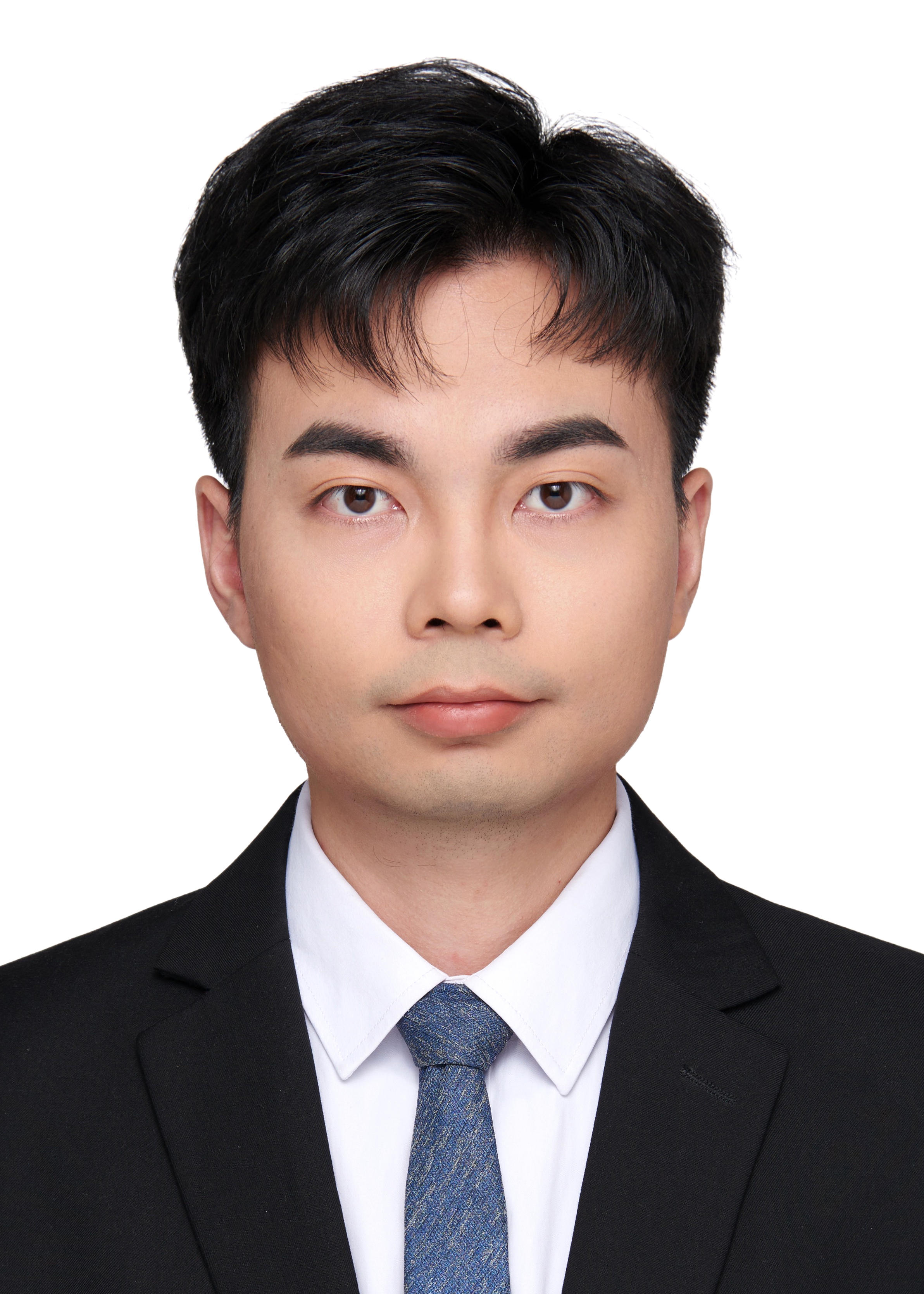}}] {Mengqi Huang} received the Ph.D. degree from the University of Science and Technology of China in 2025. He is currently a postdoctoral researcher at the University of Science and Technology of China. He has authored more than 20 papers in leading journals and conferences, including IEEE Transactions on Pattern Analysis and Machine Intelligence, CVPR, ICCV, NeurIPS, and ICML. He received the Best Student Paper Award at ACM Multimedia 2022. His research interests include 3D generation, video generation, and deep generative~models.
\end{IEEEbiography}

\begin{IEEEbiography}
[{\includegraphics[width=1in,height=1.25in,clip,keepaspectratio]{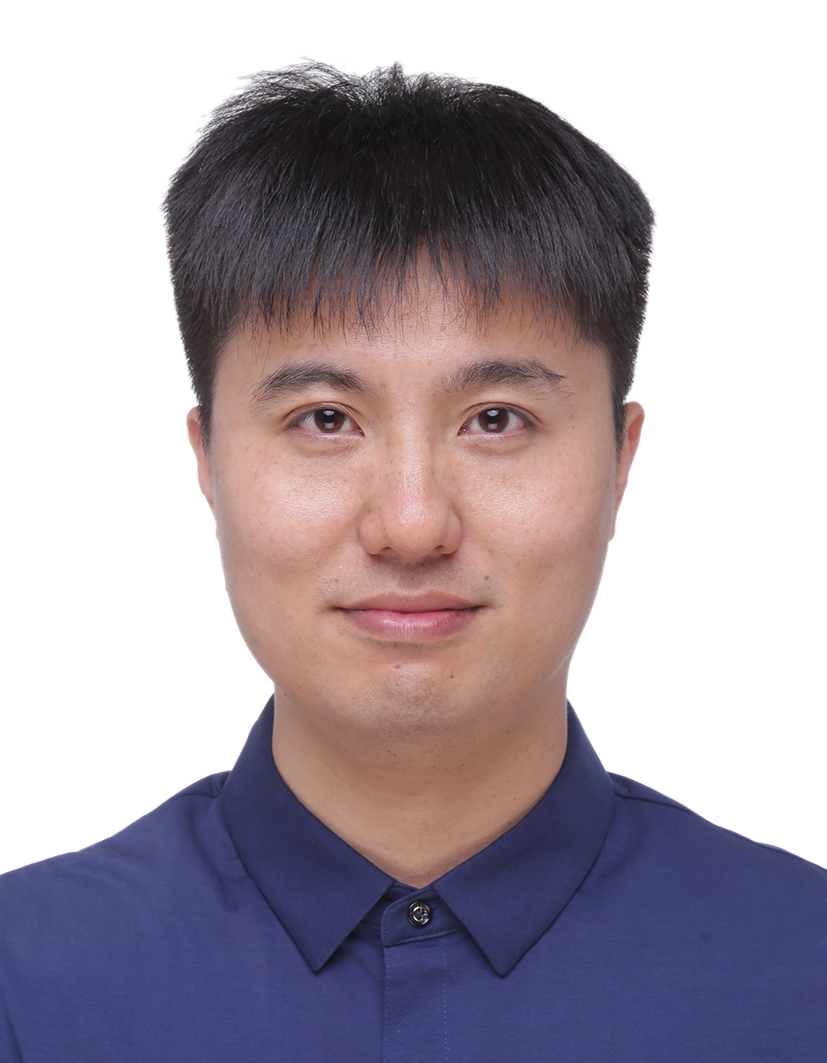}}] {Zhendong Mao} (Member, IEEE) received the Ph.D. degree in computer application technology from the Institute of Computing Technology, Chinese Academy of Sciences, in 2014. He is currently a professor at the University of Science and Technology of China. He was an assistant professor with the Institute of Information Engineering, Chinese Academy of Sciences, Beijing, from 2014 to 2018. He has authored more than 100 papers in refereed journals and conferences, including IEEE Transactions on Pattern Analysis and Machine Intelligence, IEEE Transactions on Knowledge and Data Engineering, TIP, CVPR, and ACL, accumulating more than 10,000 citations on Google Scholar. He received the Best Paper Award at PCM 2013 and the Best Student Paper Award at ACM Multimedia 2022. His research interests include cross-modal understanding and cross-modal generation. He serves as an Associate Editor of IEEE Transactions on Circuits and Systems for Video Technology (T-CSVT) and IEEE Transactions on Multimedia (T-MM).
\end{IEEEbiography}

\begin{IEEEbiography}
[{\includegraphics[width=1in,height=1.25in,clip,keepaspectratio]{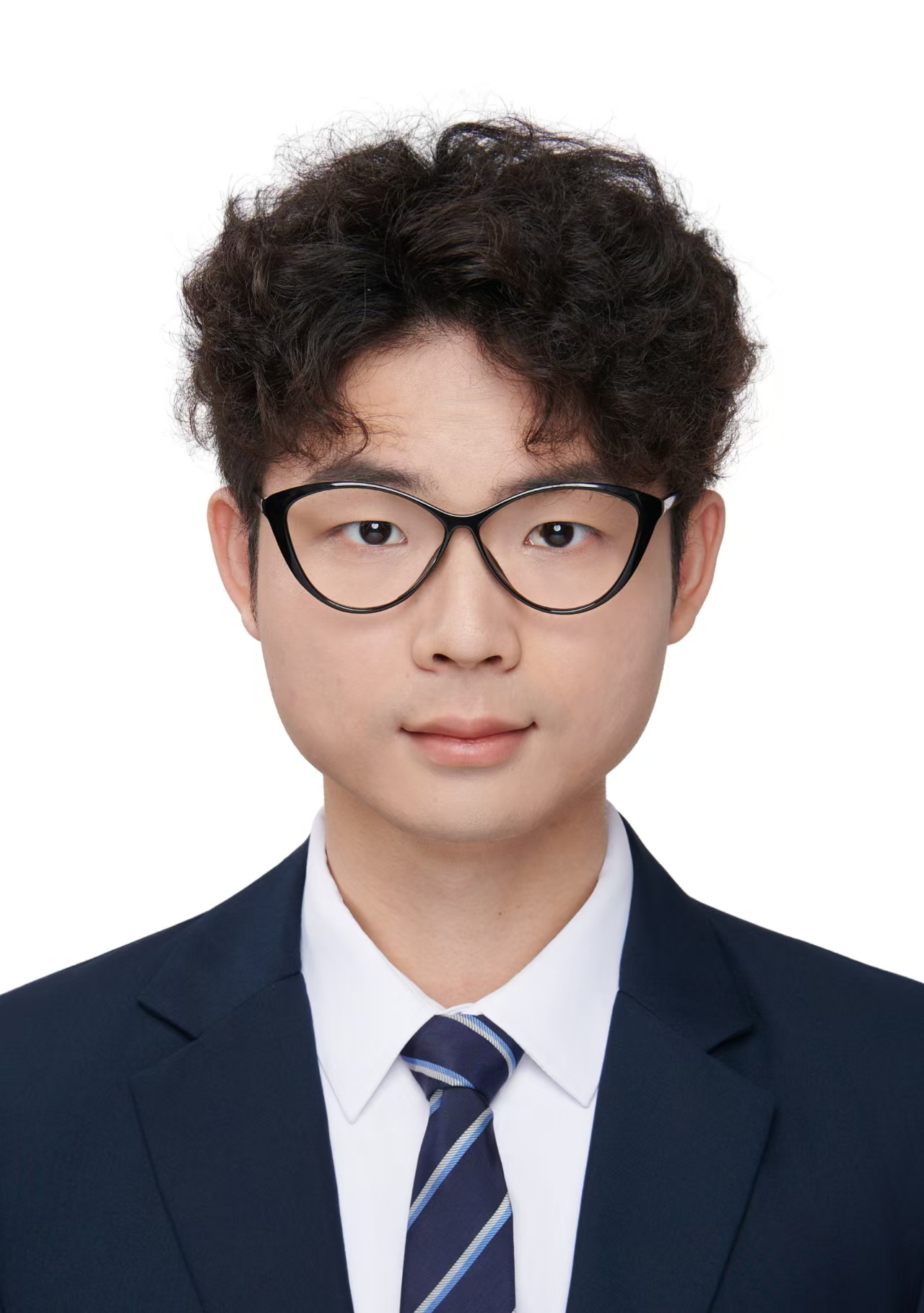}}] {Yang Zheng} received the B.S. degree from the University of Science and Technology of China in 2025. He is currently pursuing the M.S. degree at the University of Science and Technology of China. He has published papers in top-tier conferences, including AAAI and NeurIPS. His research interests include 3D generation and editing, video generation and editing, and deep generative models.
\end{IEEEbiography}

\begin{IEEEbiography}
[{\includegraphics[width=1in,height=1.25in,clip,keepaspectratio]{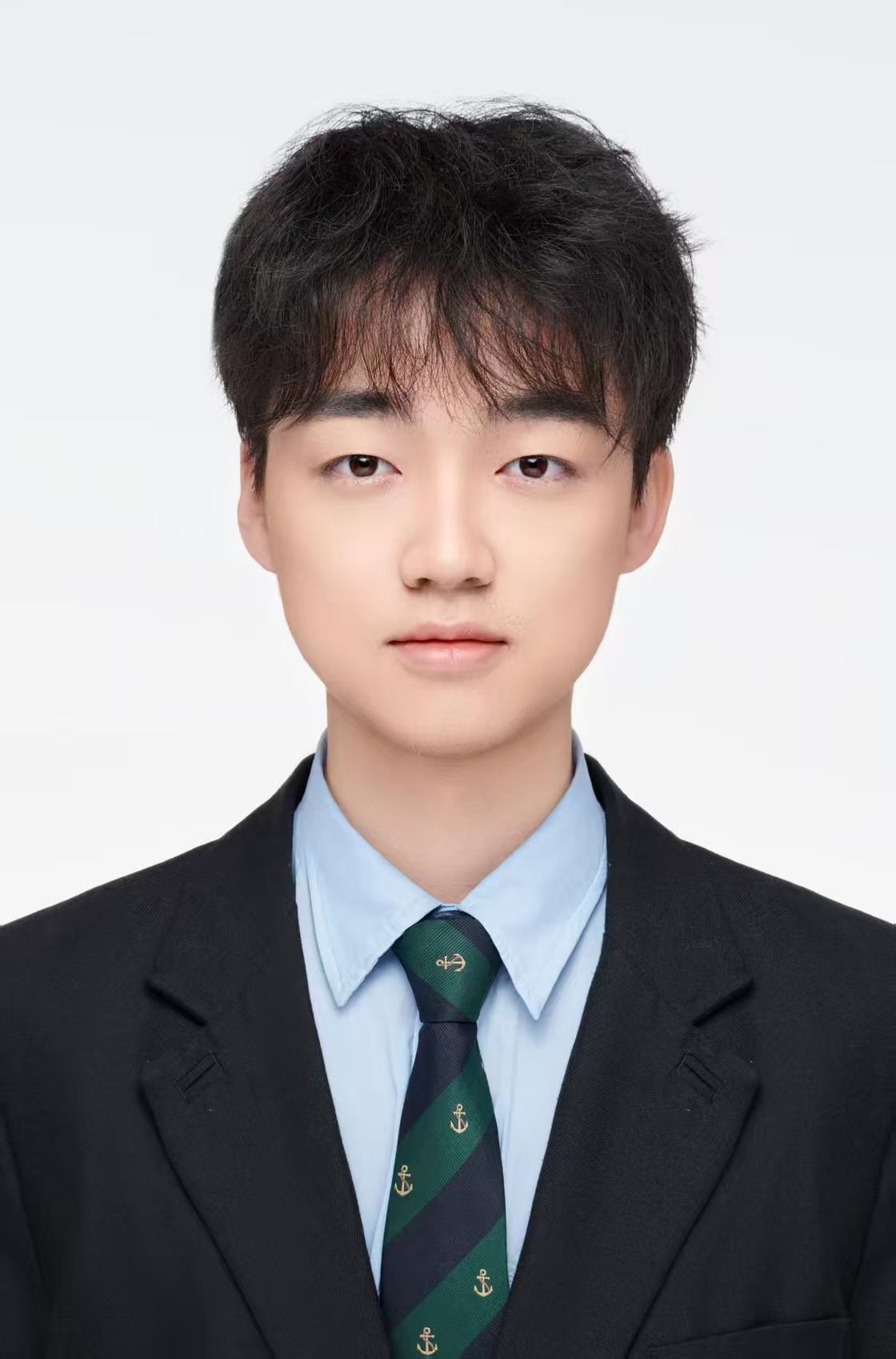}}] {Nan Chen} received the master's degree from the University of Science and Technology of China in 2026. He has published several papers in top-tier conferences, including ICCV and AAAI. His research interests lie in generative AI, focusing primarily on world models and video generation.
\end{IEEEbiography}

\begin{IEEEbiography}[{\includegraphics[width=1in,height=1.25in,clip,keepaspectratio]{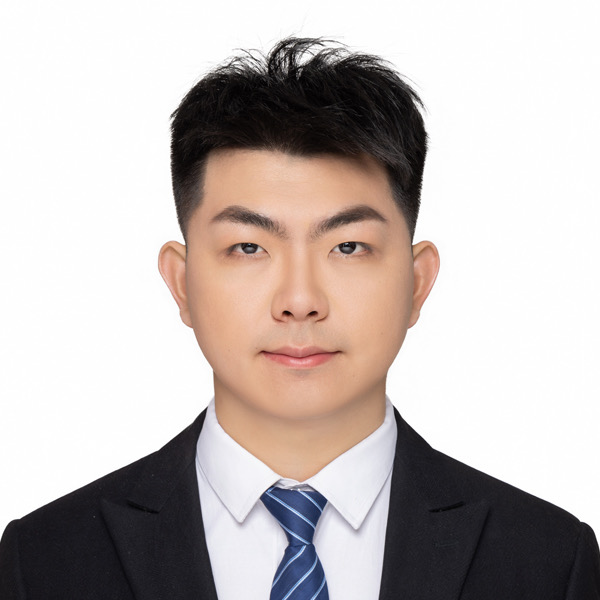}}]
{Tianhao Qi} received the Ph.D. degree in information and communication engineering from the University of Science and Technology of China in 2026. He is currently a postdoctoral scholar at the University of California, Santa Cruz. He has authored papers in conferences and journals including CVPR, ICCV, ECCV, ICLR, and IEEE Transactions on Multimedia. His research interests include visual content generation, world models, and AI agents.
\end{IEEEbiography}

\begin{IEEEbiography}[{\includegraphics[width=1in,height=1.25in,clip,keepaspectratio]{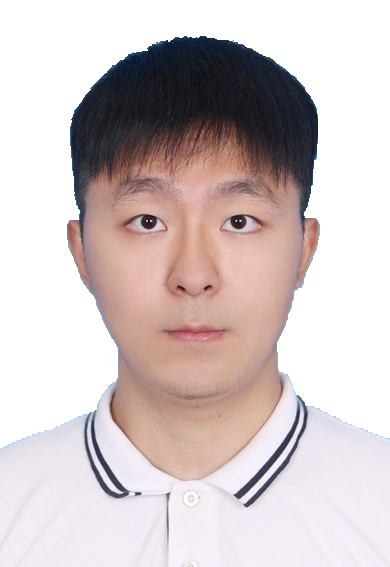}}]
{Yuxin Wang} received the Ph.D. degree from the School of Information Science and Technology, University of Science and Technology of China, Hefei, China, in 2023. His research interests include multimodal large models, video understanding, video generation, and interactive video intelligence.
\end{IEEEbiography}

\begin{IEEEbiography}[{\includegraphics[width=1in,height=1.25in,clip,keepaspectratio]{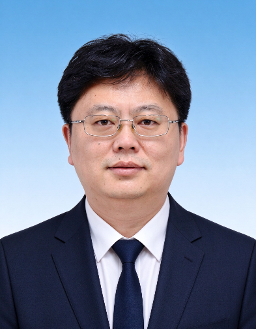}}]
{Yongdong Zhang} (M'08--SM'13--F'24) received the Ph.D. degree in electronic engineering from Tianjin University, Tianjin, China, in 2002. He is currently a professor with the School of Information Science and Technology, University of Science and Technology of China. His current research interests are in the fields of multimedia content analysis and cyberspace security. He has authored over 200 refereed journal and conference papers, accumulating more than 30,000 citations on Google Scholar. He received Best Paper Awards at PCM 2013, ICIMCS 2013, and ICME 2010, and Best Student Paper Awards at ACM Multimedia 2022 and ACM Multimedia Asia 2019. His other distinctions include the Second-Class National Science and Technology Award of China in 2019 and 2023 and the First-Class Science and Technology Award of the Chinese Institute of Electronics in 2018. He serves as Associate Editor-in-Chief of China Communications. He is a Fellow of the IEEE.
\end{IEEEbiography}

\vfill

\end{document}